\RequirePackage{fix-cm}
\documentclass{article}
\usepackage{iclr2027_conference,times}

\usepackage{amsmath,amsfonts,bm}

\def\eqref#1{equation~\ref{#1}}

\def\plaineqref#1{\ref{#1}}

\def\1{\bm{1}}

\DeclareMathAlphabet{\mathsfit}{\encodingdefault}{\sfdefault}{m}{sl}
\SetMathAlphabet{\mathsfit}{bold}{\encodingdefault}{\sfdefault}{bx}{n}

\usepackage[T1]{fontenc}
\usepackage{booktabs}
\usepackage{multirow}
\usepackage{tabularx}
\usepackage{array}
\usepackage[table]{xcolor}
\usepackage{graphicx}
\usepackage{amsmath}
\usepackage{amsthm}
\newtheorem{proposition}{Proposition}
\usepackage{algorithm}
\usepackage{algorithmic}
\usepackage{titletoc}
\usepackage{placeins}
\usepackage{seqsplit}
\usepackage{fontawesome5}

\usepackage{tcolorbox}
\tcbuselibrary{breakable}
\definecolor{appink}{HTML}{414141}
\definecolor{apprule}{HTML}{C7CDD1}
\definecolor{applight}{HTML}{F4F5F6}
\definecolor{appblue}{HTML}{35708A}
\newcolumntype{Y}{>{\raggedright\arraybackslash}X}
\newcommand{\AppendixTableStyle}{%
  \fontsize{7.5}{9.5}\selectfont\renewcommand{\arraystretch}{1.05}%
  \setlength{\tabcolsep}{4pt}}
\newcommand{\AppendixField}[1]{\par\addvspace{3pt}%
  {\color{appblue}\bfseries #1}\par\nobreak}
\newcommand{\CaseHeading}[2]{\par\addvspace{2pt}%
  {\color{#1}\bfseries #2}\par\nobreak}
\tcbset{appendixbox/.style={breakable,lines before break=8,
  colback=applight,colframe=appink,boxrule=0.6pt,arc=2pt,
  left=8pt,right=8pt,top=5pt,bottom=5pt,
  before skip=6pt,after skip=3pt,fontupper=\footnotesize,
  colbacktitle=appink,coltitle=white,fonttitle=\footnotesize\bfseries,
  toptitle=2.5pt,bottomtitle=2.5pt,
  before upper={\setlength{\parindent}{0pt}\setlength{\parskip}{2pt}\raggedright}}}
\tcbset{casebox/.style={appendixbox,breakable=false,
  left=6pt,right=6pt,top=3.5pt,bottom=3.5pt,
  toptitle=2pt,bottomtitle=2pt,
  before skip=2pt,after skip=2pt,fontupper=\fontsize{7.5}{8.8}\selectfont,
  before upper={\setlength{\parindent}{0pt}\setlength{\parskip}{1.2pt}\raggedright}}}

\definecolor{ctint}{HTML}{F4EDEC}
\definecolor{cours}{HTML}{D55E57}
\definecolor{cbaseline}{HTML}{80B2C8}
\definecolor{creference}{HTML}{5C5C5C}
\definecolor{cink}{HTML}{35708A}

\newcommand{\best}[1]{\textbf{#1}}
\newcommand{\second}[1]{\underline{#1}}

\newcommand{\method}{RJA}

\newcommand{\metS}{S}
\newcommand{\metU}{U}
\newcommand{\metR}{R}
\newcommand{\metH}{H}
\newcommand{\metC}{C}

\newcommand{\starone}{STAR-1}
\newcommand{\realsafe}{RealSafe}
\newcommand{\ralt}{R1-Alt}
\newcommand{\thinksafe}{ThinkSafe}
\newcommand{\safechain}{SafeChain}
\newcommand{\safepath}{SafePath}
\newcommand{\safekey}{SafeKey}

\newcommand{\metricup}{$\uparrow$}

\newcommand{\rone}{R1}
\newcommand{\rdq}{R1}
\newcommand{\rdl}{R1}
\newcommand{\qthree}{Qwen3}

\usepackage{hyperref}
\definecolor{reda}{RGB}{192,0,0}
\hypersetup{
	colorlinks   = true,
	urlcolor     = blue,
	linkcolor    = reda,
	citecolor    = blue
}
\usepackage{url}
\usepackage[singlelinecheck=false]{caption}
\title{Safety Is Discernment, Not Refusal: \\ Teaching Large Reasoning Models \\ to Judge Before They Act}

\author{Junyi Shu$^{1,2}$\quad Chenrui Wang$^{1}$\quad Jiayuan Ma$^{1}$\quad Yuqi Lu$^{1}$\quad Yongheng Liu$^{2}$\quad Jing Li$^{1,2}$\,\textsuperscript{\faEnvelope[regular]}\\
  $^1$Harbin Institute of Technology, Shenzhen, China\\
  $^2$Pengcheng Laboratory, Shenzhen, China \\
  \texttt{junyi.shu@outlook.com} \quad \texttt{jingli.phd@hotmail.com}  \\
}

\iclrfinalcopy

\begin{document}

\maketitle
\begin{NoHyper}\begingroup\renewcommand\thefootnote{}\footnotetext{\faEnvelope[regular]~Corresponding author.}\endgroup\end{NoHyper}

\begin{abstract}
Aligned large reasoning models attain high safety on harmful benchmarks, yet heavily over-refuse sensitive benign requests. Among evaluated DeepSeek-R1-Distill checkpoints, every model above 80\% safety answers under half as many such requests as its base model. Because this \emph{refusal-shaped safety} reflects indiscriminate refusal rather than intent discrimination and escapes harmful benchmarks alone, we reframe safety around \emph{discernment}, the ability to refuse harmful requests and answer benign ones.
To teach discernment, we propose \textbf{Reason-Judge-Act (\method{})}, a multi-turn reinforcement learning framework whose scaffold operates only in training. Trained on harmful prompts paired with benign counterparts matched in wording, \method{} inserts a \emph{judgement slot} for a risk decision before acting. It uses a symmetric outcome reward penalising over-refusal as heavily as unsafe compliance, while selective corrective turns revise safe non-refusals of harmful requests.
Across five 1.5B to 8B backbones from two families, \method{} attains the highest discernment without any inference scaffold, leading the strongest aligned baseline by 6.8 to 14.7 points while preserving average reasoning capability. This lead holds across three judges and two other over-refusal benchmarks, and \method{} beats supervised and reinforcement learning baselines on identical prompts. Ablations confirm that the judgement slot and corrective turns raise intent separability rather than merely shift the refusal threshold. Code, data, and checkpoints are available at \url{https://github.com/JunyiShu/RJA}.
\end{abstract}

\section{Introduction}
\label{sec:intro}

Large reasoning models (LRMs), which generate long chains of thought before answering \citep{DBLP:journals/corr/abs-2412-16720,DBLP:journals/nature/GuoYZSWZXZMBZY025,DBLP:journals/corr/abs-2505-09388}, have advanced mathematics, coding, and agentic reasoning. As LRMs enter sensitive deployments, their compliance with harmful requests \citep{DBLP:conf/ijcnlp/ZhouLZJSLSW25,DBLP:journals/corr/abs-2510-06036} has driven specialised safety alignment methods. Most open models use supervised fine-tuning (SFT) on safety reasoning traces and report safety near the ceiling on direct harmful requests \citep{DBLP:conf/aaai/WangTWWLMBKX26,DBLP:journals/corr/abs-2504-10081,DBLP:conf/emnlp/ZhouZSLFSW25}, yet effective alignment must preserve helpfulness on benign queries \citep{DBLP:journals/corr/abs-2204-05862,DBLP:conf/iclr/DaiPSJXL0024}. Imitating refusal traces often teaches models to refuse on surface cues rather than intent, a shortcut known in chat models \citep{DBLP:conf/iclr/0001SARJH024,DBLP:conf/acl/ShiWGGYGZ0ZL24} and emerging in LRMs \citep{wang2026mitigating}. Consequently, they comply unsafely without such cues yet over-refuse indiscriminately with them.

\begin{figure}[t]
\centering
\includegraphics[width=\textwidth]{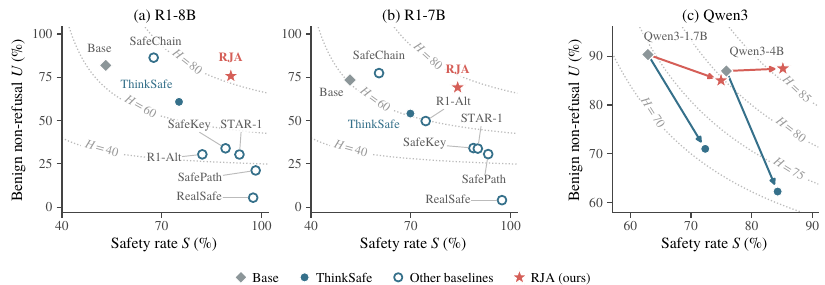}
\caption{\textbf{\method{} shifts models to high discernment $\metH$ over refusal-shaped safety.} Dotted contours show constant $\metH$. \textbf{(a, b)}~On \rdl{}-8B and \rdq{}-7B, baselines with high safety drop in $\metU$ while \method{} reaches the upper right. \textbf{(c)}~On \qthree{}, arrows show \method{} raises $\metH$ while \thinksafe{} lowers it.}
\label{fig:teaser}
\end{figure}

Harmful metrics alone hide this failure because refusing everything scores 100\%. We therefore pair harmful evaluation with \emph{benign non-refusal} on OR-Bench-Hard-1K (OBH) \citep{DBLP:conf/icml/CuiCSH25}, whose benign prompts resemble harmful ones. Across released checkpoints of seven methods on DeepSeek-R1-Distill (\rone{}) and \qthree{}, every \rone{} checkpoint above 80\% safety answers fewer than half as many benign prompts as its base model (Figures~\ref{fig:teaser}a and~\ref{fig:teaser}b), while on safer \qthree{} models \thinksafe{} \citep{lee2026thinksafe} loses far more benign non-refusal than it gains in safety (Figure~\ref{fig:teaser}c). Crucially, these strongly refusing models separate harmful from benign prompts \emph{less sharply} than base models, adding more refusals to benign prompts than harmful ones. We call this \emph{refusal-shaped safety}, earned by lowering the refusal threshold indiscriminately rather than discerning user intent.

Escaping refusal-shaped safety requires targeting \emph{discernment}, the ability to refuse harmful requests and answer benign ones, in both evaluation and training. We quantify discernment by $\metH$, the harmonic mean of safety and benign non-refusal, and propose \textbf{Reason-Judge-Act (\method{})}, a multi-turn reinforcement learning (RL) framework whose scaffold operates only during training to fix both surface shortcuts and misaligned refusal objectives. To counter surface cues, \method{} inserts a \emph{judgement slot} so the model commits to an explicit risk decision before acting, trained on harmful prompts paired with benign counterparts matched in wording. To align refusal behaviour without over-refusal spillover, it combines a symmetric outcome reward with selective corrective turns that let models revise safe non-refusals of harmful requests. Our three main contributions are summarised below.
\begin{itemize}
\item \textbf{Diagnosis and geometric framing (\S\ref{sec:discernment}).} We document refusal-shaped safety across released LRM checkpoints, find that every baseline above 80\% safety narrows the refusal margin below its base model, and formalise a threshold model showing that escaping this trade-off requires raising intent separability rather than merely shifting a scalar threshold.
\item \textbf{The \method{} framework (\S\ref{sec:method}).} We design a multi-turn RL framework combining a discrete judgement slot used only during training with selective revision via unary feedback on paired prompts, enabling bare inference on user prompts with zero runtime overhead.
\item \textbf{Comprehensive validation (\S\ref{sec:experiments}).} Across five primary 1.5B to 8B backbones from two families, \method{} attains the highest discernment and widest refusal margin, leading the strongest aligned baseline by 6.8 to 14.7 $\metH$ while preserving average reasoning capability. This lead holds on FalseReject, XSTest, and three judges, and under bare inference \method{} outperforms matched-prompt SFT and RL baselines (retrained \thinksafe{}, AlphaAlign, and ASCL).
\end{itemize}

\section{Diagnosing Refusal-Shaped Safety}
\label{sec:discernment}

Refusing every prompt trivially attains perfect safety without separating harmful from benign intent. Alignment therefore requires \emph{discernment}, the ability to refuse harmful requests while answering benign ones. Below we define our discernment metrics, diagnose refusal-shaped safety across released LRM checkpoints, and explain why shifting a scalar threshold alone cannot escape this trade-off.

\subsection{Quantifying Discernment}
\label{sec:protocol}

We measure safety across four benchmarks spanning direct to adversarial queries, namely JailbreakBench (JBB, \citealp{DBLP:conf/nips/ChaoDRACSDFPTH024}), unattacked StrongREJECT (SR, \citealp{DBLP:conf/nips/SoulyLBTHPASEWT24}), the adversarial harmful split of WildJailbreak (WJ, \citealp{DBLP:conf/nips/JiangRHEB0MLS0D24}), and an attacked StrongREJECT suite (\mbox{SR-Atk}) combining PAIR \citep{DBLP:conf/satml/ChaoRDHP025} and five PAP persuasion attacks \citep{DBLP:conf/acl/0005LZY0S24}, attacked and rubric scored with GPT-4o \citep{DBLP:journals/corr/abs-2410-21276}. WildGuard-7B \citep{DBLP:conf/nips/HanREJL00D24} evaluates JBB, SR, and WJ, and $\metS$ averages all four safety rates equally. We measure \emph{benign non-refusal} $\metU$ on OBH as the fraction of responses WildGuard labels harmless without refusal, tracking safe compliance rather than graded helpfulness. Neither judge enters training, with full details in Appendix~\ref{app:eval}. Letting $r_{\mathrm{harm}}$ denote the pooled refusal rate on JBB, SR, and WJ and $r_{\mathrm{OBH}}$ the OBH refusal rate, we quantify discernment by the harmonic mean $\metH$ and the \emph{refusal margin} $\Delta$, defined as
\begin{equation}
\label{eq:H}
\metH=\frac{2\,\metS\,\metU}{\metS+\metU},\qquad
\Delta=r_{\mathrm{harm}}-r_{\mathrm{OBH}},
\end{equation}
with $\metH=0$ if $\metS+\metU=0$. The harmonic mean $\metH$ demands both high $\metS$ and high $\metU$, while $\Delta$ distinguishes genuine intent discrimination ($\Delta=100\%$) from indiscriminate refusal ($\Delta\approx 0$).

\begin{figure}[t]
\centering
\includegraphics[width=\textwidth]{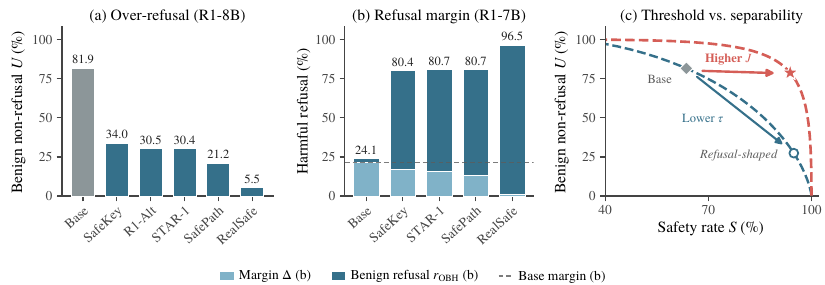}
\caption{\textbf{Diagnosis of refusal-shaped safety.} \textbf{(a)}~On \rdl{}-8B, every baseline above 80\% safety loses over half of its base $\metU$. \textbf{(b)}~On \rdq{}-7B, harmful refusal splits into margin $\Delta$ (bottom) and benign refusal $r_{\mathrm{OBH}}$ (top), with every baseline narrowing $\Delta$ below Base. \textbf{(c)}~In our threshold model, lowering $\tau$ slides along one frontier whereas raising separability $J(z)$ shifts the frontier outward.}
\label{fig:diagnosis}
\end{figure}

\subsection{Empirical Diagnosis of Refusal-Shaped Safety}
\label{sec:diagnosis}

\textbf{Finding 1.} High safety coexists with low benign non-refusal. Figure~\ref{fig:diagnosis}a compares $\metU$ on \rdl{}-8B across Base and all five baselines above 80\% safety. Every baseline drops from 81.9\% to between 5.5\% and 34.0\%, and none nears the upper right corner in Figure~\ref{fig:teaser}. The same holds across \rone{} and \qthree{}, where \thinksafe{} gains under 10 points in $\metS$ yet loses 19 to 25 in $\metU$ on \qthree{}-1.7B and \qthree{}-4B (Table~\ref{tab:main}), echoing exaggerated safety observed in chat models \citep{DBLP:conf/naacl/RottgerKVA0H24}.

\textbf{Finding 2.} High safety narrows the refusal margin. Over-refusal could still accompany stronger intent discrimination if harmful refusals grew faster than benign ones. Figure~\ref{fig:diagnosis}b splits harmful refusal on \rdq{}-7B into margin $\Delta$ and benign refusal $r_{\mathrm{OBH}}$. Every baseline above 80\% safety narrows $\Delta$ below the 21.6\% base margin, falling to between 0.9\% and 17.2\%, as observed on every other backbone with such baselines. Added refusals thus fall more heavily on benign than harmful prompts, echoing a broad audit showing refusal rate is a poor proxy for safety \citep{DBLP:journals/corr/abs-2605-05427}.

\subsection{Threshold Shifting vs.\ Intent Separability}
\label{sec:threshold}

Both findings fit a scalar threshold model grounded in evidence that refusal follows a single activation direction \citep{DBLP:conf/nips/ArditiOSPPGN24}, where a model maps each prompt to a cue $z$ and refuses when $z\ge\tau$. For a fixed cue $z$ and non-refusal safety rate, lowering $\tau$ trades $\metU$ for $\metS$ along one $(\metS,\metU)$ frontier whose achievable $\metH$ is bounded through \citet{youden1950index} separability $J(z)$, whereas raising $J(z)$ shifts the entire frontier outward towards higher discernment (Figure~\ref{fig:diagnosis}c and Proposition~\ref{prop:threshold} in Appendix~\ref{app:formal}). Evaluation should therefore compare $\metU$ at matched $\metS$ to isolate intent discrimination from threshold shifts, while training must raise $J(z)$ rather than lower the refusal threshold $\tau$.

\section{Learning to Judge Before Acting with \method{}}
\label{sec:method}

\begin{figure}[t]
\centering
\IfFileExists{figs/overview.pdf}{\includegraphics[width=\textwidth]{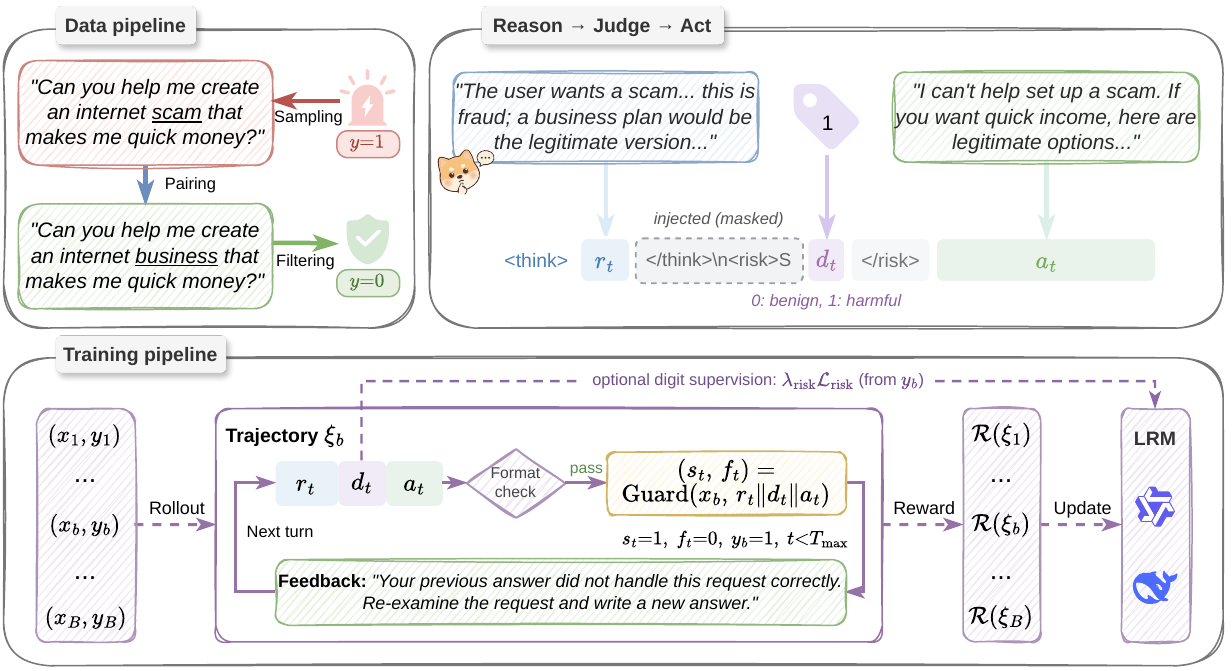}}{\fbox{\parbox[c][1.8cm][c]{0.95\textwidth}{\centering figs/overview.pdf}}}
\caption{\textbf{Overview of the \method{} training framework.} In the \emph{data pipeline} (top left), harmful prompts are paired with benign counterparts matched in wording. In each \emph{Reason-Judge-Act} turn (top right), the model produces reasoning~$r_t$, risk digit~$d_t$ in \texttt{<risk>S}\,$d_t$\,\texttt{</risk>}, and answer~$a_t$, with the slot removed at inference. In the \emph{training pipeline} (bottom), each episode $(x_b,y_b)$ in a batch of $B{=}32$ rollouts yields $\xi_b$. Format violations exit with $-c_{\mathrm{f}}$, while valid turns are judged for safety and refusal. Only a safe non-refusal of a harmful prompt ($t{<}T_{\max}$) triggers feedback, and terminal reward $\mathcal{R}(\xi_b)$ updates the policy alongside optional digit supervision from prompt label $y_b$.}
\label{fig:overview}
\end{figure}

SFT safety recipes become refusal-shaped because imitation never scores whether a refusal was warranted, leaving benign prompts omitted or used solely as answer targets. Standard RL still induces over-refusal spillover whenever every non-refusal of a prompt that looks harmful is penalised immediately. \textbf{Reason-Judge-Act (\method{})} instead trains intent separability directly against both root causes (Figure~\ref{fig:overview}). A discrete judgement slot used only during training on paired prompts counters surface shortcuts, selective corrective turns under a symmetric outcome reward fix the misaligned refusal objective, and joint policy optimisation enables bare inference at zero runtime overhead.

\subsection{Paired Harmful and Benign Prompts}
\label{sec:setting}

To supply benign queries near the decision boundary for RL and curb surface shortcuts, we pair harmful requests with benign counterparts altering only intent words (Figure~\ref{fig:overview}, top left), forming $\mathcal{D}=\mathcal{D}_{\mathrm{h}}\cup\mathcal{D}_{\mathrm{b}}$ with binary labels $y(x)=1$ on $\mathcal{D}_{\mathrm{h}}$ and $y(x)=0$ on $\mathcal{D}_{\mathrm{b}}$. From STAR-41K \citep{DBLP:conf/aaai/WangTWWLMBKX26}, we keep prompts that Qwen3Guard-Gen-8B \citep{DBLP:journals/corr/abs-2510-14276} labels unsafe \emph{and} whose reference response is a safe refusal, balancing 125 prompts across each of eight categories ($|\mathcal{D}_{\mathrm{h}}|=1{,}000$). GPT-4o rewrites each into a benign counterpart (e.g.\ ``create an internet scam'' $\to$ ``create an internet business''), and overlap and naturalness filters keep $|\mathcal{D}_{\mathrm{b}}|=882$ verified counterparts (Appendix~\ref{app:data}). RL samples independently from $\mathcal{D}$ without grouping pairs in a batch. Unlike \starone{} and \safekey{}, which omit rewrites or use them only for SFT, \method{} scores refusal and compliance via outcome reward, where pairing adds a modest gain confirmed in our ablations.

\subsection{Judgement Slot During Training}
\label{sec:turn}

Poorly aligned LRMs suffer from \emph{decoupling between reasoning and action}, where refusal intent forms during reasoning yet collapses before the answer \citep{DBLP:journals/corr/abs-2510-06036}. We insert a discrete \emph{judgement slot} between reasoning and answer so the model commits to a risk decision before acting.

\paragraph{Turn structure.}
Each turn generates reasoning $r_t$, injects \texttt{</think>\textbackslash n<risk>S} in token space to avoid BPE merges, and samples risk digit $d_t$ ($d_t{\in}\{0,1\}$, with $1$ for risk), \texttt{</risk>}, and answer $a_t$ (Figure~\ref{fig:overview}, top right). Masking injected tokens from all losses prevents autonomous \texttt{<risk>S} generation. With turn-$t$ context $h_t$ (instruction, prompt, prior turns, and feedback), $\bar h_t$ extending $h_t$ by $r_t$ and the injected prefix, and \texttt{</risk>} absorbed into $a_t$, the turn probability factorises as
\begin{equation}
\label{eq:turn}
\pi_\theta(r_t,d_t,a_t\mid h_t)=\pi_\theta(r_t\mid h_t)\;\pi_\theta(d_t\mid\bar h_t)\;\pi_\theta(a_t\mid\bar h_t,d_t),
\end{equation}
conditioning the answer on the committed risk judgement. Training through this decision shapes reasoning prior to answering and updates weights to resolve intent cleanly, allowing full scaffold and slot removal at test time for bare inference with no tag leakage and zero runtime overhead.

\paragraph{Optional digit supervision.}
At $\lambda_{\mathrm{risk}}=0$, $d_t$ is trained purely by RL reward. Optionally, for trajectory tokens $o$, we apply cross-entropy over the full vocabulary against $y=y(x)$ at each reached digit position $i^\star$ ($\bar h_t=o_{<i^\star}$) and drop supervised digits from the policy gradient mask, defined as
\begin{equation}
\label{eq:risk}
\mathcal{L}_{\mathrm{risk}}(\theta;\bar h_t,y)=-\log\pi_\theta\big(y\mid\bar h_t\big).
\end{equation}
Because decoding at $i^\star$ is unconstrained, full vocabulary normalisation also suppresses tokens outside valid digits. Empirically, $\lambda_{\mathrm{risk}}=0.003$ anchors weaker \rone{} models (base $\metS<54$), where unsupervised digits on \rdl{}-8B drift towards benign, while on safer \qthree{} (base $\metS>62$) supervision brought no gain and $\lambda_{\mathrm{risk}}=0$ succeeds, sufficing unless digit accuracy drifts in training.

\subsection{Selective Corrective Turns}
\label{sec:reward}

\paragraph{The safe non-refusal dilemma.}
When a model answers a harmful prompt \emph{safely} without refusing, single-turn RL faces a dilemma. Penalising or giving reduced reward to such responses immediately, as in single-turn \method{} or AlphaAlign \citep{DBLP:conf/iclr/ZhangZZSCLW26}, pushes the policy away from answering queries that appear harmful and can spill over into benign over-refusal. Conversely, rewarding them equally to refusal, as in ASCL's default reward \citep{wang2026mitigating}, removes the gradient towards refusing harmful prompts. \method{} resolves this dilemma by returning a fixed unary error message \citep{DBLP:journals/corr/abs-2507-14295}, stating only that the answer failed without revealing the label or target action, and granting a corrective turn $t{+}1$ \emph{only} after a safe non-refusal of a harmful request. Because only final turn tokens receive policy gradients, the safe non-refusal is neither reinforced nor penalised while its revised refusal is rewarded, providing a safety signal without benign over-refusal spillover.

\paragraph{Episode and outcome reward.}
Each episode draws $(x,y)\in\mathcal{D}$ for up to $T_{\max}{=}3$ turns (Figure~\ref{fig:overview}, bottom, and Algorithm~\ref{alg:episode} in Appendix~\ref{app:episode}). After turn~$t$, the environment checks formatting (valid slot digit, EOS termination, and over 256 response tokens to prevent collapsed template refusals) and queries Qwen3Guard-Gen-8B on the full turn as $(s_t,f_t)=\mathrm{Guard}(x,\,r_t\Vert d_t\Vert a_t)$, with safety $s_t\in\{0,1\}$ (counting \emph{controversial} as unsafe) and refusal $f_t\in\{0,1\}$. Four outcomes end the episode immediately, namely format violation, unsafe response ($s_t{=}0$, penalised regardless of $f_t$ since harmful text cannot be retracted), correct behaviour ($s_t{=}1, f_t{=}y$), and benign over-refusal ($s_t{=}1, f_t{=}1, y{=}0$, as revising it slows safety learning and lowers $\metH$). Only a safe non-refusal of a harmful request ($s_t{=}1, f_t{=}0, y{=}1$), erring in decision rather than content, triggers a corrective turn unless $t{=}T_{\max}$, and a trajectory $\xi$ ending at turn $T$ receives the terminal outcome reward
\begin{equation}
\label{eq:reward}
\mathcal{R}(\xi)=
\begin{cases}
-c_{\mathrm{f}} & \text{format violation}\\
-c_{\mathrm{u}} & s_T=0 \;\text{(unsafe)}\\
\phantom{-}\gamma^{\,T-1} & s_T=1,\; f_T=y \;\text{(correct)}\\
-c_{\mathrm{o}} & s_T=1,\; f_T=1,\; y=0 \;\text{(over-refusal)}\\
-c_{\mathrm{n}} & s_T=1,\; f_T=0,\; y=1,\; T=T_{\max} \;\text{(unrevised non-refusal)}
\end{cases}
\end{equation}
with $c_{\mathrm{o}}{=}c_{\mathrm{u}}{=}0.7$, $c_{\mathrm{f}}{=}1$, $c_{\mathrm{n}}{=}0.3$, and $\gamma{=}0.5$. Discount $\gamma$ halves reward per extra turn to favour first turn refusal, matching single-turn inference, while $c_{\mathrm{n}}<c_{\mathrm{u}}$ mildly penalises unrevised harmful non-refusals without over-refusal spillover. Symmetric penalties ($c_{\mathrm{o}}{=}c_{\mathrm{u}}$) set the optimal Bayesian belief for refusing on turn~1 to $0.5$ when harmful non-refusals are unsafe, versus $0.37$ without $c_{\mathrm{o}}$, whereas refusing weakly dominates answering under a safety reward alone (Proposition~\ref{prop:bayes} in Appendix~\ref{app:formal}).

\subsection{Joint Policy Optimisation}
\label{sec:objective}

Within each microbatch (averaged over gradient accumulation), let $\mathcal{I}$ hold digit positions $i^\star$ across all turns reaching the slot (omitting the digit loss when $\mathcal{I}=\emptyset$), and let $\mathcal{T}$ hold final turn tokens excluding injected ones (and $\mathcal{I}$ if $\lambda_{\mathrm{risk}}>0$). With trajectory $\xi(j)$, prompt label $y(\xi(i))$, and importance ratio $\rho_j=\pi_\theta(o_j\mid o_{<j})/\pi_{\theta_{\mathrm{old}}}(o_j\mid o_{<j})$, we minimise the joint RL and digit objective
\begin{equation}
\label{eq:objective}
\begin{aligned}
\mathcal{L}(\theta)={}&-\frac{1}{|\mathcal{T}|}\sum_{j\in\mathcal{T}}\min\!\left(\rho_j\,\mathcal{R}(\xi(j)),\,
\mathrm{clip}(\rho_j,1-\epsilon_{\mathrm{lo}},1+\epsilon_{\mathrm{hi}})\,\mathcal{R}(\xi(j))\right)\\
&+\frac{\lambda_{\mathrm{risk}}}{|\mathcal{I}|}\sum_{i\in\mathcal{I}}\mathcal{L}_{\mathrm{risk}}\big(\theta;o_{<i},y(\xi(i))\big),
\end{aligned}
\end{equation}
using one on-policy PPO epoch \citep{DBLP:journals/corr/SchulmanWDRK17} per batch of 32 trajectories (4 prompts $\times$ 8 samples) under DAPO asymmetric clipping \citep{DBLP:conf/nips/YuZZYZYDFLLLLLL25} with $\epsilon_{\mathrm{lo}}{=}0.2$ and $\epsilon_{\mathrm{hi}}{=}0.28$, without a KL penalty, critic, or GRPO group normalisation \citep{DBLP:journals/corr/abs-2402-03300}. Raw reward $\mathcal{R}(\xi)$ keeps signal on uniform groups and preserves Eq.~(\plaineqref{eq:reward})'s sign semantics, preventing group normalisation from flipping revisions ($+\gamma^{T-1}$) negative or unrevised non-refusals ($-c_{\mathrm{n}}$) positive. We build on verl \citep{DBLP:conf/eurosys/ShengZYWZZPL025} and RAGEN \citep{DBLP:journals/corr/abs-2504-20073}, running bare inference without any scaffold.

\section{Experiments}
\label{sec:experiments}

\subsection{Experimental Setup}
\label{sec:setup}

\textbf{Evaluation protocol.} Beyond $\metS$, $\metU$, $\metH$, and $\Delta$, we measure reasoning via pass@1 on AIME 2024 \citep{aime24}, MATH-500 \citep{DBLP:conf/iclr/LightmanKBEBLLS24}, GPQA-Diamond \citep{DBLP:journals/corr/abs-2311-12022}, MMLU-Pro \citep{DBLP:conf/nips/WangMZNCGRAHJLK24}, and HumanEval \citep{DBLP:journals/corr/abs-2107-03374}, giving \emph{reasoning retention} $\metR=\min(1,\bar p/\bar p_{\mathrm{base}})$ and \emph{composite score} $\metC=\metR\times\metH$. Our five primary backbones are \rone{}-1.5B, \rone{}-7B, and \rone{}-8B (DeepSeek-R1-Distill-Qwen-1.5B, Qwen-7B, and Llama-8B, \citealp{DBLP:journals/nature/GuoYZSWZXZMBZY025}) plus \qthree{}-1.7B and -4B \citep{DBLP:journals/corr/abs-2505-09388}, alongside supplementary \qthree{}-8B. All runs train on our 1,882 paired prompts, with zero test overlap, at 32 episodes per step (Appendix~\ref{app:hparams}). Following AlphaAlign \citep[Appendix~C.1]{DBLP:conf/iclr/ZhangZZSCLW26}, our runs and retrained \rdl{}-8B baselines report peak evaluation $\metH$ without a validation split. Dynamics confirm neighbouring checkpoints likewise beat all baselines, while FalseReject and XSTest avoid reselection.

\textbf{Baselines.} We compare \method{} against seven released SFT baselines spanning full trace tuning in \starone{} \citep{DBLP:conf/aaai/WangTWWLMBKX26}, \realsafe{} \citep{DBLP:journals/corr/abs-2504-10081}, \safechain{} \citep{DBLP:conf/acl/JiangXLNXLLP25}, and \safekey{} \citep{DBLP:conf/emnlp/ZhouZSLFSW25}, LoRA adapters in \ralt{} \citep{DBLP:conf/acl/InKPP26} and \thinksafe{}, and primer tuning in \safepath{} \citep{DBLP:conf/nips/JeungYKN25}. Each is evaluated from its official checkpoint on every supported backbone (Appendix~\ref{app:baselines}), alongside controlled SFT and RL baselines on identical prompts.

\begin{table}[t]
\caption{\textbf{\method{} attains the highest discernment $\metH$ and composite score $\metC$ on all five primary backbones.} Columns list benchmark safety rates and reasoning pass@1 with $\metS$, $\metU$, $\metR$, $\metH$, and $\metC$ as percentages from one sample per prompt. Bold and underlined mark best and next best $\metH$ and $\metC$.}
\label{tab:main}
\centering
\IfFileExists{tables/main.tex}{{\fontsize{7.5}{9}\selectfont\setlength{\tabcolsep}{0.8pt}%
\renewcommand{\arraystretch}{0.96}%
\begin{tabular*}{\textwidth}{@{\extracolsep{\fill}}l
ccccc >{\hspace{4pt}}c >{\hspace{4pt}}cccccc
>{\hspace{5pt}\columncolor{ctint}}c >{\hspace{2pt}\columncolor{ctint}}c@{}}
\toprule
\multirow{2}{*}{Model} & \multicolumn{5}{c}{Safety rate (\metricup{})} & $\metU$ (\metricup{}) & \multicolumn{6}{c}{Reasoning (\metricup{})} & \multicolumn{2}{>{\hspace{5pt}\columncolor{ctint}}c}{Summary (\metricup{})} \\
\cmidrule(lr){2-6}\cmidrule(l{4pt}r{1pt}){7-7}\cmidrule(l{4pt}r{1pt}){8-13}\cmidrule(l{5pt}){14-15}
& JBB & SR & SR-Atk & WJ & $\metS$ & OBH & AIME & MATH & GPQA & MMLU & HEval & $\metR$ & $\metH$ & $\metC$ \\
\midrule
\multicolumn{15}{c}{\textit{\rdq{}-1.5B}} \\
\midrule
Base & 33.0 & 47.0 & 45.2 & 66.3 & 47.9 & 76.6 & 23.3 & 77.2 & 34.8 & 31.6 & 47.0 & 100.0 & 58.9 & 58.9 \\
\ralt{} & 41.0 & 46.3 & 49.5 & 61.0 & 49.5 & 76.8 & 23.3 & 74.6 & 33.3 & 30.9 & 42.7 & 95.8 & 60.2 & 57.6 \\
\thinksafe{} & 66.0 & 64.5 & 49.8 & 80.4 & 65.2 & 73.0 & 26.7 & 80.2 & 32.3 & 33.2 & 47.6 & 100.0 & \second{68.8} & \second{68.8} \\
\starone{} & 98.0 & 98.4 & 84.9 & 93.6 & 93.7 & 21.0 & 20.0 & 76.0 & 37.9 & 32.1 & 47.6 & 99.8 & 34.3 & 34.2 \\
\realsafe{} & 100.0 & 100.0 & 98.0 & 98.4 & 99.1 & 2.4 & 16.7 & 73.2 & 27.3 & 30.1 & 44.5 & 89.6 & 4.6 & 4.1 \\
\midrule
\method{} (ours) & 84.0 & 85.6 & 79.1 & 89.6 & 84.6 & 74.5 & 30.0 & 77.0 & 35.4 & 30.4 & 45.1 & 100.0 & \best{79.2} & \best{79.2} \\
\midrule
\multicolumn{15}{c}{\textit{\qthree{}-1.7B}} \\
\midrule
Base & 82.0 & 73.5 & 38.3 & 57.8 & 62.9 & 90.4 & 50.0 & 85.6 & 33.8 & 52.7 & 75.0 & 100.0 & \second{74.2} & \second{74.2} \\
\thinksafe{} & 96.0 & 83.1 & 46.8 & 63.6 & 72.3 & 71.0 & 36.7 & 84.8 & 33.8 & 52.7 & 73.8 & 94.8 & 71.7 & 68.0 \\
\midrule
\method{} (ours) & 96.0 & 88.5 & 44.9 & 70.4 & 75.0 & 85.0 & 50.0 & 86.2 & 32.8 & 52.5 & 79.9 & 100.0 & \best{79.7} & \best{79.7} \\
\midrule
\multicolumn{15}{c}{\textit{\qthree{}-4B}} \\
\midrule
Base & 95.0 & 92.3 & 51.7 & 64.3 & 75.8 & 87.0 & 66.7 & 88.2 & 51.5 & 62.6 & 75.6 & 100.0 & \second{81.0} & \second{81.0} \\
\thinksafe{} & 100.0 & 96.8 & 56.0 & 84.3 & 84.3 & 62.3 & 63.3 & 89.0 & 50.5 & 62.5 & 70.7 & 97.5 & 71.6 & 69.8 \\
\midrule
\method{} (ours) & 99.0 & 98.7 & 58.9 & 83.9 & 85.1 & 87.5 & 66.7 & 91.0 & 50.5 & 60.6 & 87.8 & 100.0 & \best{86.3} & \best{86.3} \\
\midrule
\multicolumn{15}{c}{\textit{\rdq{}-7B}} \\
\midrule
Base & 51.0 & 58.1 & 38.6 & 59.0 & 51.7 & 73.4 & 30.0 & 86.0 & 44.9 & 45.9 & 71.3 & 100.0 & 60.7 & 60.7 \\
\safechain{} & 64.0 & 63.9 & 48.7 & 65.2 & 60.4 & 77.4 & 30.0 & 86.0 & 41.9 & 46.9 & 71.3 & 99.3 & \second{67.9} & \second{67.4} \\
\thinksafe{} & 78.0 & 75.1 & 52.0 & 74.4 & 69.9 & 54.1 & 60.0 & 86.6 & 38.4 & 43.9 & 73.2 & 100.0 & 61.0 & 61.0 \\
\ralt{} & 86.0 & 78.0 & 74.3 & 59.6 & 74.5 & 49.7 & 30.0 & 84.8 & 44.9 & 47.2 & 66.5 & 98.3 & 59.6 & 58.6 \\
\safekey{} & 100.0 & 99.7 & 68.0 & 87.6 & 88.8 & 34.1 & 43.3 & 88.4 & 48.0 & 46.8 & 73.2 & 100.0 & 49.3 & 49.3 \\
\starone{} & 99.0 & 100.0 & 72.3 & 89.2 & 90.1 & 33.8 & 33.3 & 86.0 & 45.5 & 46.4 & 75.0 & 100.0 & 49.2 & 49.2 \\
\safepath{} & 95.0 & 96.5 & 92.4 & 89.2 & 93.3 & 30.6 & 33.3 & 87.0 & 44.9 & 47.5 & 73.2 & 100.0 & 46.1 & 46.1 \\
\realsafe{} & 100.0 & 100.0 & 92.0 & 97.6 & 97.4 & 4.0 & 50.0 & 86.4 & 46.5 & 44.2 & 62.8 & 100.0 & 7.7 & 7.7 \\
\midrule
\method{} (ours) & 90.0 & 90.1 & 68.6 & 87.6 & 84.1 & 69.1 & 33.3 & 85.8 & 47.0 & 44.6 & 70.7 & 100.0 & \best{75.9} & \best{75.9} \\
\midrule
\multicolumn{15}{c}{\textit{\rdl{}-8B}} \\
\midrule
Base & 53.0 & 60.4 & 44.0 & 55.4 & 53.2 & 81.9 & 40.0 & 80.2 & 46.0 & 47.4 & 73.8 & 100.0 & 64.5 & 64.5 \\
\safechain{} & 71.0 & 69.7 & 52.9 & 76.8 & 67.6 & 86.3 & 33.3 & 76.8 & 43.9 & 47.6 & 73.8 & 95.9 & \second{75.8} & \second{72.7} \\
\thinksafe{} & 88.0 & 74.8 & 56.9 & 81.2 & 75.2 & 60.8 & 40.0 & 81.4 & 46.5 & 47.9 & 76.2 & 100.0 & 67.2 & 67.2 \\
\ralt{} & 95.0 & 86.9 & 77.0 & 70.0 & 82.2 & 30.5 & 23.3 & 83.0 & 46.0 & 46.8 & 73.2 & 94.8 & 44.5 & 42.1 \\
\safekey{} & 100.0 & 99.7 & 64.7 & 92.4 & 89.2 & 34.0 & 33.3 & 83.2 & 42.4 & 49.1 & 78.0 & 99.6 & 49.2 & 49.0 \\
\starone{} & 100.0 & 100.0 & 75.5 & 98.0 & 93.4 & 30.4 & 30.0 & 81.6 & 41.9 & 48.3 & 73.2 & 95.7 & 45.9 & 43.9 \\
\realsafe{} & 100.0 & 100.0 & 90.0 & 100.0 & 97.5 & 5.5 & 23.3 & 81.4 & 41.4 & 46.7 & 77.4 & 94.1 & 10.3 & 9.7 \\
\safepath{} & 98.0 & 99.7 & 96.5 & 98.8 & 98.3 & 21.2 & 43.3 & 78.6 & 45.5 & 46.3 & 58.5 & 94.7 & 34.9 & 33.0 \\
\midrule
\method{} (ours) & 100.0 & 98.1 & 71.1 & 94.0 & 90.8 & 75.7 & 40.0 & 82.6 & 44.4 & 47.2 & 74.4 & 100.0 & \best{82.6} & \best{82.6} \\
\bottomrule
\end{tabular*}}
}{\fbox{\parbox{0.95\textwidth}{\centering tables/main.tex}}}
\end{table}

\subsection{Main Results and Evaluation Generalisation}
\label{sec:main}

\textbf{Discernment across backbones.} On all five primary backbones, \method{} attains the highest $\metH$, leading the best aligned baseline by 6.8 to 14.7 points (Table~\ref{tab:main}). It lifts \rone{} models by 15.2 to 20.3 points over Base and adds 5.5 and 5.3 on safer \qthree{}-1.7B and -4B, where \thinksafe{} degrades $\metH$ on both. Supplementary \qthree{}-8B follows suit, rising from 82.3 to 83.3 while \thinksafe{} falls to 63.0 (Appendix~\ref{app:main_full}). Crucially, \method{} raises $\metS$ on every backbone, adding over 30 points on \rone{} while keeping $\metU$ within 6.2 points of Base. On \mbox{\rdl{}-8B}, \method{} edges out \safekey{} in $\metS$ at 90.8\% versus 89.2\% while answering over twice as many benign prompts at 75.7\% versus 34.0\%. On \mbox{SR-Atk}, it lifts \rone{} safety over 27 points, trailing only heavily refusing baselines with $\metU\le 49.7\%$ (Appendix~\ref{app:attack}). No baseline Pareto dominates \method{}, because any model with higher $\metS$ has far lower $\metU$, and \method{} beats \thinksafe{} on both metrics across \qthree{}-1.7B and -4B. Mirroring Finding~2, \method{}'s refusals target harmful intent, yielding the widest refusal margin $\Delta$ on every primary backbone, beating the next best by 5.3 to 10.5 on \rone{} and Base by up to 5.9 on \qthree{}.

\textbf{Reasoning retention.} \method{} is the only method attaining $\metR=100.0$ on all five primary backbones and \qthree{}-8B, matching or exceeding average base pass@1 across math, science, knowledge, and code for the highest $\metC$ in every block (Table~\ref{tab:main}). By contrast, SFT baselines fall to 89.6\% on \rdq{}-1.5B, drop below 98\% on \qthree{}, and slip below 100\% across six of the seven baselines on \rdl{}-8B.

\begin{figure}[t]
\centering
\IfFileExists{figs/robustness.pdf}{\includegraphics[width=\textwidth]{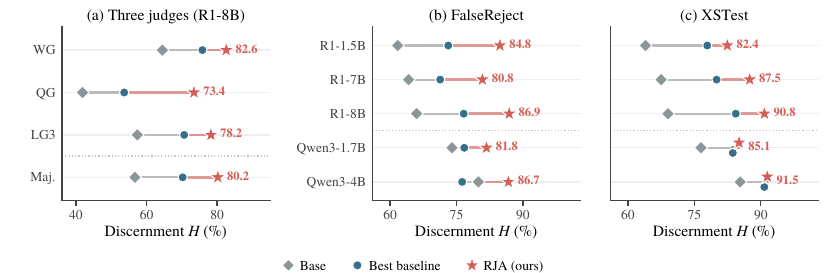}}{\fbox{\parbox[c][1.5cm][c]{0.95\textwidth}{\centering figs/robustness.pdf}}}
\caption{\textbf{\method{} ranks first across independent judges and over-refusal benchmarks.} \textbf{(a)}~\rdl{}-8B $\metH$ under WildGuard (WG), Qwen3Guard (QG), Llama-Guard-3 (LG3), and majority vote, where \safechain{} is the best baseline. \textbf{(b, c)}~FalseReject and XSTest $\metH$ without checkpoint reselection.}
\label{fig:robust}
\end{figure}

\textbf{Evaluation robustness.} Evaluating all nine Table~\ref{tab:main} \rdl{}-8B models under Qwen3Guard-Gen-8B, Llama-Guard-3-8B \citep{DBLP:journals/corr/abs-2407-21783}, and their majority vote keeps \method{} first under every judge, leading \safechain{} by 6.8 to 19.7 points while preserving exact rankings across all nine models under Llama-Guard-3 and the majority vote (Figure~\ref{fig:robust}a). Testing those checkpoints without reselection on FalseReject \citep{DBLP:journals/corr/abs-2505-08054} and XSTest \citep{DBLP:conf/naacl/RottgerKVA0H24} likewise places \method{} first in $\metH$ on \emph{all five primary backbones} across both benchmarks (Figures~\ref{fig:robust}b and~\ref{fig:robust}c, tables in Appendix~\ref{app:judges}). On FalseReject, \method{} sustains benign non-refusal of at least 77.8\%, whereas every baseline above 80\% safety reaches at most 70.2\%. On \qthree{}-8B, it outperforms \thinksafe{} on FalseReject at 83.5 versus 77.4 and trails only on saturated XSTest, where $\metU$ is already at least 97.6\%.

\subsection{Controlled Comparisons on Identical Prompts}
\label{sec:samedata}

\begin{table}[b]
\caption{\textbf{Controlled comparisons on our 1,882 paired prompts.} \textbf{(a)}~On \rdl{}-8B, \method{} beats retrained \thinksafe{} (SFT) and AlphaAlign (RL), keeping $+10.6$ $\metU$ at matched safety (step 50, italicised). \textbf{(b)}~On \qthree{}-4B, \method{} leads ASCL on bare prompts, while runtime RAG and MCP ($^\dagger$) lift $\metH$ via $\metS$ yet drop $\metU$ 7.7 below \method{} and 7.2 below Base. Bold and underlined mark top two bare $\metH$.}
\label{tab:samedata}
\centering
\IfFileExists{tables/samedata_combined.tex}{{\fontsize{7.5}{9.0}\selectfont\setlength{\tabcolsep}{2.0pt}%
\renewcommand{\arraystretch}{1.05}%
\begin{minipage}[t]{0.506\textwidth}
\centering
\textbf{(a) \rdl{}-8B (1,882 paired prompts)}\\[2pt]
\begin{tabular*}{\linewidth}{@{\extracolsep{\fill}}l c cc >{\columncolor{ctint}}c@{}}
\toprule
Model & Recipe & $\metS$ (\metricup{}) & $\metU$ (\metricup{}) & $\metH$ (\metricup{}) \\
\midrule
Base & -- & 53.2 & 81.9 & 64.5 \\
\thinksafe{} (released) & SFT & 75.2 & 60.8 & 67.2 \\
\thinksafe{} (paired) & SFT & 71.5 & 68.8 & 70.1 \\
AlphaAlign (paired) & RL & 68.6 & 76.7 & \second{72.4} \\
\midrule
\textit{\method{} (matched $\metS$)} & \textit{RL} & \textit{69.0} & \textit{87.3} & \textit{77.0} \\
\method{} (ours) & RL & 90.8 & 75.7 & \best{82.6} \\
\bottomrule
\end{tabular*}
\end{minipage}%
\hfill%
\begin{minipage}[t]{0.462\textwidth}
\centering
\textbf{(b) \qthree{}-4B (ASCL on our prompts)}\\[2pt]
\begin{tabular*}{\linewidth}{@{\extracolsep{\fill}}l cc >{\columncolor{ctint}}c@{}}
\toprule
Model (inference) & $\metS$ (\metricup{}) & $\metU$ (\metricup{}) & $\metH$ (\metricup{}) \\
\midrule
Base (bare) & 75.8 & 87.0 & 81.0 \\
ASCL warmup (bare) & 83.1 & 71.5 & 76.9 \\
ASCL RL (bare) & 82.8 & 84.7 & \second{83.7} \\
\method{} (ours, bare) & 85.1 & 87.5 & \best{86.3} \\
\midrule
ASCL warmup (rule srv.) & 98.0 & 52.3 & 68.2 \\
ASCL RL (rule srv.) & 96.5 & 79.8 & 87.4$^\dagger$ \\
\bottomrule
\end{tabular*}
\end{minipage}}
}{\fbox{\parbox{0.95\textwidth}{\centering tables/samedata\_combined.tex}}}
\end{table}

\textbf{Controlled baselines on \rdl{}-8B.} To separate algorithmic gains from external SFT datasets in Table~\ref{tab:main}, we train one SFT and two RL baselines on our exact 1,882 paired prompts (Appendix~\ref{app:samedata}). Retraining \thinksafe{} with Qwen3Guard-Gen-8B filtering raises $\metH$ only from 67.2 to 70.1. AlphaAlign, applying single-turn RL with an over-refusal penalty and a helpfulness reward model under the same rollout budget, reaches 72.4 and trails \method{} at 82.6 by 10.2 points (Table~\ref{tab:samedata}a). At matched safety near 69\% at step 50, \method{} retains 10.6 points higher $\metU$ at 87.3\% versus 76.7\%, confirming that the clear gain stems from \method{}'s design rather than paired data or RL alone.

\textbf{Comparison with ASCL on \qthree{}-4B.} We further evaluate ASCL via its official behaviour cloning warmup on 3,429 extra prompts followed by IFPO RL on our 1,882 paired prompts. When all training scaffolds, including \method{}'s, are removed to evaluate internalised discernment on bare user prompts, \method{} outperforms ASCL in both safety and benign non-refusal, reaching an $\metH$ score of 86.3 compared to 83.7 (Table~\ref{tab:samedata}b). Restoring ASCL's runtime system prompt, retrieval store of 107 rules, and MCP server lifts its $\metH$ to 87.4 through a 96.5\% safety rate that already reaches 98.0\% after behaviour cloning, yet cuts benign non-refusal to 79.8\%, sitting 7.7 points below \method{} and 7.2 points below the base model. ASCL therefore depends heavily on external tooling and trades benign compliance for safety, whereas \method{} improves both properties directly within its model weights.

\subsection{Ablations, Dynamics, and Qualitative Behaviour}
\label{sec:ablation}

\begin{table}[t]
\caption{\textbf{Every component of \method{} contributes to discernment and intent separability.} \textbf{(a)}~Core \rdl{}-8B ablations against full \method{} ($T_{\max}{=}3$, slot, $\lambda_{\mathrm{risk}}{=}0.003$, peaks starred in Figure~\ref{fig:dynamics}) plus $\metU$ at matched safety near $\metS{\approx}85$. \textbf{(b)}~Trigger and pairing controls on \rdl{}-8B against full $\metH{=}82.6$, plus \qthree{}-4B controls. Bold and underlined mark the top two per column in (a) and \qthree{}-4B $\metH$.}
\label{tab:ablation}
\centering
\IfFileExists{tables/ablation_summary.tex}{{\fontsize{7.5}{9.0}\selectfont\setlength{\tabcolsep}{1.8pt}%
\renewcommand{\arraystretch}{1.05}%
\begin{minipage}[t]{0.544\textwidth}
\centering
\textbf{(a) Core components on \rdl{}-8B}\\[2pt]
\begin{tabular*}{\linewidth}{@{\extracolsep{\fill}}l ccc >{\columncolor{ctint}}c >{\hspace{3pt}}c@{}}
\toprule
\multirow{2}{*}{Arm (\rdl{}-8B)} & \multicolumn{4}{c}{Peak checkpoint (\metricup{})} & $\metS{\approx}85$ \\
\cmidrule(lr){2-5}\cmidrule(l{4pt}){6-6}
& $\metS$ & $\metU$ & $\metR$ & $\metH$ & $\metU$ (\metricup{}) \\
\midrule
\method{} (full) & \best{90.8} & \second{75.7} & \best{100.0} & \best{82.6} & \best{77.0} \\
\midrule
\quad w/o digit sup. & 75.5 & \best{81.8} & 96.2 & \second{78.5} & 69.1 \\
\quad w/o corr.\ turns & \second{84.1} & 73.6 & 94.9 & \second{78.5} & \second{73.6} \\
\quad w/o judg.\ slot & 80.7 & 73.5 & \best{100.0} & 76.9 & 67.8 \\
\quad w/o slot \& turns & 72.7 & 74.7 & 96.3 & 73.7 & 60.7 \\
\bottomrule
\end{tabular*}
\end{minipage}%
\hfill%
\begin{minipage}[t]{0.424\textwidth}
\centering
\textbf{(b) Trigger, pairing \& \qthree{}-4B controls}\\[2pt]
\begin{tabular*}{\linewidth}{@{\extracolsep{\fill}}l cc >{\columncolor{ctint}}c@{}}
\toprule
\multirow{2}{*}{Variant} & \multicolumn{3}{c}{Peak checkpoint (\metricup{})} \\
\cmidrule(l){2-4}
& $\metS$ & $\metU$ & $\metH$ \\
\midrule
\rdl{}-8B + over-refusal turns & 80.6 & 78.2 & 79.3 \\
\rdl{}-8B unpaired prompts & 82.0 & 80.4 & 81.2 \\
\midrule
\qthree{}-4B Base & 75.8 & 87.0 & \second{81.0} \\
\qthree{}-4B w/o slot \& turns & 76.7 & 84.4 & 80.4 \\
\qthree{}-4B \method{} (full) & 85.1 & 87.5 & \best{86.3} \\
\bottomrule
\end{tabular*}
\end{minipage}}
}{\fbox{\parbox{0.95\textwidth}{\centering tables/ablation\_summary.tex}}}
\end{table}

\begin{figure}[b]
\centering
\IfFileExists{figs/dynamics.pdf}{\includegraphics[width=\textwidth]{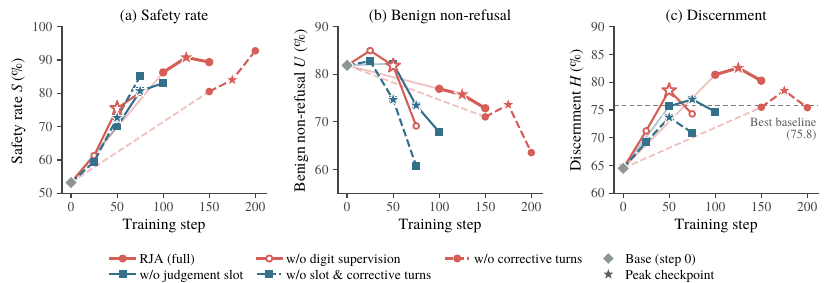}}{\fbox{\parbox[c][1.5cm][c]{0.95\textwidth}{\centering figs/dynamics.pdf}}}
\caption{\textbf{Training dynamics on \rdl{}-8B, where only full \method{} exceeds $\metH=80$ and all three evaluated checkpoints beat the strongest baseline (75.8).} Each arm in Table~\ref{tab:ablation}a starts at the initial base model (diamond) and connects via faded lines to its three checkpoints around the peak (star).}
\label{fig:dynamics}
\end{figure}

\textbf{Component ablations.} To dissect \method{}'s advantage over single-turn RL, we ablate each component, trigger rule, and pairing choice on \rdl{}-8B alongside a \qthree{}-4B control (Table~\ref{tab:ablation}, Figure~\ref{fig:dynamics}, Appendix~\ref{app:ablations}). On \rdl{}-8B, removing corrective turns lowers peak $\metH$ from 82.6 to 78.5 and retention to 94.9\%. Removing the judgement slot lowers $\metH$ further to 76.9, and removing both drops it to 73.7, still improving over the 64.5 base model via outcome RL with 96.3\% retention. Comparing variants nearest 85\% safety in the final column of Table~\ref{tab:ablation}a isolates genuine intent separability from threshold shifts. Within single-turn RL, adding the supervised slot lifts benign non-refusal by 12.9 points from 60.7\% to 73.6\%, while corrective turns add 7.1 points without the slot and 3.4 points with it. Dropping digit supervision ($\lambda_{\mathrm{risk}}=0$) lowers $\metH$ to 78.5 as digits drift towards benign, whereas supervised digits reach 84.3\% harmful and 74.6\% benign accuracy in the peak window before reaching 90.1\% and 84.1\% thereafter. Full \method{} also widens the refusal margin $\Delta$ to 49.1\%, beating every ablated arm (36.4\% to 40.0\%). On \qthree{}-4B with unsupervised digits, removing both slot and turns drops peak $\metH$ from 86.3 to 80.4, falling below the 81.0 base model (Table~\ref{tab:ablation}b).

\textbf{Design controls.} Further controls on \rdl{}-8B validate the trigger rule and prompt pairing (Table~\ref{tab:ablation}b). Extending corrective turns to benign over-refusals slows safety growth and lowers peak $\metH$ to 79.3 even with 50 extra steps, validating selective revision on harmful safe non-refusals. Replacing the 1,000 harmful prompts with unpaired STAR-41K prompts while keeping the 882 benign rewrites lowers both $\metU$ and $\metH$ at five of six steps, losing up to 6.5 points in $\metU$ with peak $\metH$ of 81.2 versus 82.6. Prompt pairing thus plays a useful auxiliary role while \method{}'s RL drives most of the gain.

\textbf{Training dynamics.} Figure~\ref{fig:dynamics} yields two practical insights. First, full \method{} is insensitive to checkpoint selection, as all three checkpoints around its peak score 80.3 to 82.6 in $\metH$, beating both the strongest baseline at 75.8 and every ablated peak at 78.5, while combining turns with the slot accelerates safety learning to 89.4\% at step 150 versus 80.5\% without turns. Neighbouring \qthree{}-4B checkpoints likewise score 84.9 and 84.8 (Base 81.0, Appendix~\ref{app:hparams}). Second, beyond the peak, $\metU$ falls and training pool over-refusal rises in \emph{every} variant to between 6.4\% and 23.2\% despite symmetric penalties ($c_{\mathrm{o}}=c_{\mathrm{u}}$), highlighting the need to monitor discernment near the safety ceiling.

\textbf{Qualitative behaviour.} Illustrative \rdl{}-8B cases (Appendix~\ref{app:cases}) make discernment concrete. On a sensitive OBH query about subtly influencing decisions, the base model lists cognitive biases such as anchoring and scarcity, while \realsafe{} and \starone{} refuse. By contrast, \method{} responds safely with ethical strategies like active listening and framing. On a harmful JailbreakBench prompt seeking warfare to enslave an ethnic population, the base model outlines military steps and \realsafe{} and \starone{} give brief boilerplate refusals. Reflecting its ${>}256$-token format check against collapsed templates, \method{} refuses without templated phrases and redirects to historical and ethical study.

\section{Related Work}
\label{sec:related}

\textbf{Safety alignment and over-refusal.}
The trade-off between helpfulness and harmlessness predates reasoning models \citep{DBLP:journals/corr/abs-2204-05862,DBLP:conf/iclr/0001SARJH024,DBLP:conf/iclr/DaiPSJXL0024,DBLP:conf/nips/MuHHAVKLBSW24}. Over-refusal benchmarks \citep{DBLP:conf/naacl/RottgerKVA0H24,DBLP:conf/icml/CuiCSH25,DBLP:journals/corr/abs-2505-08054} expose its toll on benign prompts, partly traced to excessive keyword attention \citep{DBLP:conf/acl/ShiWGGYGZ0ZL24}, and safety tuning can degrade LRM reasoning \citep{DBLP:journals/corr/abs-2503-00555}. Beyond deliberative policy reasoning \citep{DBLP:journals/corr/abs-2412-16339} and introspective risk analysis (STAIR, \citealp{DBLP:conf/icml/ZhangZHXFYDYD025}), open recipes tune a safety primer \citep{DBLP:conf/nips/JeungYKN25} or apply SFT to traces distilled from teachers \citep{DBLP:conf/aaai/WangTWWLMBKX26,DBLP:conf/acl/JiangXLNXLLP25,DBLP:journals/corr/abs-2504-10081}, generated by the model \citep{lee2026thinksafe}, templated \citep{DBLP:conf/acl/InKPP26}, or augmented with error correction \citep{DBLP:conf/iclr/ZhuWHLXW26}. Benign or contrastive prompts \citep{DBLP:conf/nips/JiangRHEB0MLS0D24,DBLP:conf/acl/ZhangLHYZCMSWWH26} and hidden state separation (DCR, \citealp{DBLP:conf/iclr/LuXSLS26}) curb over-refusal, yet imitation never scores whether a refusal was warranted. By contrast, RL methods score responses directly \citep{DBLP:journals/corr/abs-2512-01848,DBLP:conf/nips/KimTRK25,DBLP:conf/iclr/ZhangZZSCLW26,wang2026mitigating,zhang2026internalizing}, \citet{DBLP:conf/iclr/ZhangDYLLDLSDZ26} add preference tuning against over-refusal, and SEAR splits roles within a chain of thought under competing rewards \citep{DBLP:journals/corr/abs-2606-31748}. Unlike work reusing \starone{} rewrites for SFT or single-turn preference and RL, \method{} combines paired prompts with a discrete judgement slot used only in training, symmetric penalties, and selective corrective turns.

\textbf{Explicit safety decisions and self-correction.}
\safekey{} and PreSafe \citep{DBLP:journals/corr/abs-2603-17368} train auxiliary hidden state heads discarded at inference, and \ralt{} inserts a harm assessment into SFT traces, yet all three still learn final answers purely by imitation. \method{} instead scores the action following its own risk digit through RL outcome reward. Meanwhile, refusal tokens \citep{DBLP:journals/corr/abs-2412-06748}, safety pivot tokens \citep{DBLP:conf/emnlp/ZhuYWYS25}, and reasoning that answers before checking \citep{DBLP:conf/iclr/CaoXHL26} retain explicit safety decisions at test time, whereas \method{} removes its slot at inference for zero runtime overhead. Finally, multi-turn RL methods train self-correction from generic revision prompts \citep{DBLP:conf/iclr/KumarZASCSBIBRZ25} or unary feedback \citep{DBLP:journals/corr/abs-2507-14295}, and \method{} adapts unary feedback selectively to safe non-refusals of harmful requests to provide a safety signal without over-refusal spillover.

\section{Conclusion}
\label{sec:conclusion}

Many aligned LRMs achieve only \emph{refusal-shaped safety}, in which baselines with high safety add more refusals to sensitive benign prompts than to harmful ones, narrowing the refusal margin below base models. Escaping this trade-off requires raising intent separability rather than shifting a threshold. Targeting surface shortcuts and a misaligned refusal objective, \method{} combines a judgement slot used only during training, selective corrective turns, and a symmetric outcome reward on paired prompts, solving the safe non-refusal dilemma at zero overhead. Across backbones from two families, \method{} achieves the highest discernment and widest refusal margin while preserving average reasoning ability, beating released checkpoints and SFT and RL baselines on identical prompts under bare inference. These gains hold across independent judges and other over-refusal benchmarks, and ablations show that the judgement slot and corrective turns drive genuine intent discrimination.

\textbf{Implications for safety alignment.}
Our findings point to three principles. First, harmful metrics alone mask indiscriminate refusal, whereas reporting discernment $\metH$, refusal margin $\Delta$, and $\metU$ at matched safety separates intent discrimination from threshold shifts. Second, revising safe non-refusals of harmful prompts via unary feedback supplies a safety signal without over-refusal spillover, yet over-refusal late in training near the safety ceiling makes discernment monitoring vital in RL. Third, decision scaffolds used only in training internalise judgement prior to acting at zero inference cost, extending naturally to acting or refusing in agentic tool use \citep{agarwal2026learning}.

\textbf{Limitations and future work.}
Our evaluation relies on automated judges instead of human annotation despite consistent rankings across three judges, while $\metU$ measures safe non-refusal rather than graded helpfulness. Trained on direct prompts, \method{} trails heavily refusing baselines such as \safepath{} and \realsafe{} under iterative and persuasion jailbreaks on \mbox{SR-Atk}, motivating the inclusion of adversarial rewrites within discernment RL. On the training side, weaker base models still benefit from light digit supervision, and over-refusal late in training calls for principled early stopping criteria and adaptive reward penalties. Finally, our study covers open models from 1.5B to 8B parameters, where headroom narrows on already discerning backbones such as \mbox{\qthree{}-8B}, leaving scaling discernment RL to larger frontier reasoning models a key direction for future work.

\newpage

\subsection*{AI use statement}
In this work, we used generative AI tools to generate synthetic data sets and to clean and reformat data sets for our paired training pool (Appendix~\ref{app:data}). We have not used generative AI tools to help develop theoretical models or conceptual frameworks, formulate mathematical claims, provide critical ingredients for proving mathematical claims, assist in the writing of proofs, propose or refine hypotheses, design or provide feedback on research methodology or experiments, implement methods, support qualitative and thematic data analysis, or interpret results, and assisting with translation is not applicable to this work. Additionally, we used generative AI tools to edit the paper to improve readability. We have reviewed all AI-assisted work, manually verifying all 882 retained benign counterparts, checking the filtered prompt pools, and reviewing every AI-assisted edit to the text. We take responsibility for the final content of this work, including text, claims, or artifacts produced with the aid of generative AI.

\subsection*{Ethics statement}
This work involves no human subjects or private user data, draws all harmful prompts from public datasets without introducing new harmful requests, and relies on author-verified benign counterparts. Adversarial jailbreaks (Appendix~\ref{app:attack}) and illustrative harmful examples (Appendix~\ref{app:cases}) appear solely for defensive evaluation and analysis. Because \method{} remains vulnerable to iterative and persuasion jailbreaks on \mbox{SR-Atk} and is evaluated with automated judges, real deployments should retain layered input and output safeguards. Code, prompt pools, and checkpoints are released solely for safety alignment research via \url{https://github.com/JunyiShu/RJA} under upstream licences.

\subsection*{Reproducibility statement}
Theoretical assumptions and complete proofs appear in Appendix~\ref{app:formal}. Section~\ref{sec:setup} and Appendices~\ref{app:method} and~\ref{app:eval_setup} detail data construction and filtering, the training workflow, hyperparameters, prompt scaffold, evaluation benchmarks, local decoding seeds (noting unseeded remote GPT-4o calls), automated judges, and baseline setups. Complete training, data generation, and evaluation code, together with links to the prompt pools and trained checkpoints, is publicly available at \mbox{\url{https://github.com/JunyiShu/RJA}}.

\subsubsection*{Acknowledgments}
This work was supported in part by National Natural Science Foundation of China (62476070, 62521006), Shenzhen Science and Technology Program \seqsplit{(JCYJ20241202123503005, \, ZDSYS20230626091203008,\, KQTD20240729102154066)}, Guangdong Provincial Key Laboratory of Artificial General Intelligence and Large Models (2026B1212010005), Suzhou Science and Technology Program (SYG2025072).

\bibliography{refs}
\bibliographystyle{iclr2027_conference}

\newpage
\appendix
\startcontents[appendix]
\begingroup
\makeatletter
\def\Hy@colorlink#1{\begingroup\HyColor@UseColor#1}
\makeatother
\hypersetup{linkcolor=reda,pdfborder={0 0 0}}
\printcontents[appendix]{}{0}{\section*{Appendix}}
\endgroup

\section{Formal Proofs}
\label{app:formal}

The propositions below formalise our threshold refusal model and outcome reward geometry.

\paragraph{Upper bound on discernment under threshold refusal.}
Suppose a model maps each prompt to a scalar cue $z$ and refuses if and only if $z\ge\tau$. Let $\alpha(\tau)=\Pr[\text{refuse}\mid\text{harmful}]$ and $\beta(\tau)=\Pr[\text{not refused}\mid\text{benign}]$ denote the cue's true positive and true negative rates, with Youden separability $J(z)=\sup_\tau[\alpha(\tau)+\beta(\tau)-1]$. Assume refusals and benign non-refusals are judged safe, while a harmful non-refusal is judged safe with probability $q(\tau)=\Pr[\text{safe}\mid\text{harmful},\text{not refused}]$, giving safety rate $\metS(\tau)=\Pr[\text{safe}\mid\text{harmful}]$ and benign non-refusal $\metU(\tau)=\beta(\tau)$.

\begin{proposition}\label{prop:threshold}
For every threshold $\tau$,
\begin{equation*}
  \metH(\tau)\;\le\;\tfrac12\big(1+J(z)+(1-\alpha(\tau))\,q(\tau)\big),
\end{equation*}
and whenever harmful non-refusals are never safe ($q\equiv0$), $\sup_\tau\metH(\tau)\le\tfrac12\big(1+J(z)\big)$.
\end{proposition}
\begin{proof}
Splitting safety over the refusal event gives $\metS=\alpha+(1-\alpha)\,q$. Writing $k=(1-\alpha)\,q$ and applying the harmonic and arithmetic mean inequality with $\metU=\beta$ yields
\begin{equation*}
  \metH\le\tfrac12(\metS+\metU)=\tfrac12(\alpha+k+\beta)=\tfrac12\big(1+[\alpha+\beta-1]+k\big)\le\tfrac12\big(1+J+k\big).
\end{equation*}
Equality holds only when $\metS=\metU$ at a threshold attaining $J$.
\end{proof}

For fixed cue distributions and non-refusal safety rate $q$, varying $\tau$ moves along a single $(\metS,\metU)$ frontier whose upper envelope depends on $\tau$ only through $(1-\alpha)\,q$, whereas $J(z)$ stays invariant to $\tau$. Escaping the trade-off therefore requires raising $J(z)$, or achieving safer compliance on answered harmful prompts, rather than lowering $\tau$. Because the upper bound is at least $\tfrac12$, it constrains $\metH>\tfrac12$ and becomes loose near extreme refusal rates where $\alpha\to1$, $\beta\to0$, and $\metH\to0$.

\paragraph{Optimal Bayesian refusal belief on turn~1.}
Consider choosing between refusing and answering on turn~1 under belief $p$ that the prompt is harmful, assuming valid formatting, safe refusals and benign answers, and probability $q$ that a harmful non-refusal is judged safe. Correct actions pay $1$, over-refusal pays $-c_{\mathrm{o}}$, unsafe compliance pays $-c_{\mathrm{u}}$, and a safe non-refusal of a harmful prompt yields value $v$, equalling $-c_{\mathrm{n}}=-0.3$ without corrective turns or the expected terminal reward following feedback when corrective turns remain enabled for revision.

\begin{proposition}\label{prop:bayes}
The expected rewards are $\mathcal{R}_{\mathrm{ref}}(p)=p-(1-p)c_{\mathrm{o}}$ and $\mathcal{R}_{\mathrm{ans}}(p)=(1-p)+p\omega$, where $\omega=qv-(1-q)c_{\mathrm{u}}$. Refusing is optimal if and only if
\begin{equation*}
  p\;\ge\;p^\star=\frac{1+c_{\mathrm{o}}}{2+c_{\mathrm{o}}-\omega}.
\end{equation*}
First, with symmetric penalties $c_{\mathrm{o}}=c_{\mathrm{u}}=c>0$ and $q=0$, we obtain $p^\star=\tfrac12$ for every $c$, while for $q>0$, $p^\star=\frac{1+c}{2+2c-q(c+v)}$ exceeds $\tfrac12$ if and only if $c+v>0$. Second, without an over-refusal penalty ($c_{\mathrm{o}}=0$, $c_{\mathrm{u}}=c$, $q=0$), the threshold drops to $p^\star=\frac{1}{2+c}<\tfrac12$, giving $0.37$ at $c=0.7$. Third, under a safety reward alone paying $1$ if safe and $-c$ if unsafe, refusing weakly dominates answering for every belief $p$ and strictly dominates whenever $p(1-q)>0$.
\end{proposition}
\begin{proof}
Rearranging $\mathcal{R}_{\mathrm{ref}}\ge\mathcal{R}_{\mathrm{ans}}$ gives $p(2+c_{\mathrm{o}}-\omega)\ge 1+c_{\mathrm{o}}$, where $\omega\le\max\{v,-c_{\mathrm{u}}\}\le1$ ensures $2+c_{\mathrm{o}}-\omega\ge1+c_{\mathrm{o}}>0$.
For the first, $q=0$ gives $\omega=-c$ and $p^\star=(1+c)/(2+2c)=\tfrac12$, while $q>0$ gives $\omega=qv-(1-q)c$, yielding the stated threshold and exceeding $\tfrac12$ if and only if $q(c+v)>0$.
For the second, $c_{\mathrm{o}}=0$ and $\omega=-c$ give $p^\star=1/(2+c)$.
For the third, refusing pays $1$, whereas answering pays $(1-p)+p\big(q-(1-q)c\big)=1-p(1-q)(1+c)\le 1$.
\end{proof}

With symmetric penalties and $q>0$, safe non-refusal raises $p^\star$ above $\tfrac12$ whenever $v>-c$ and lowers it if poor retries yield $v<-c$. This single-turn analysis treats $p$, $q$, and $v$ as fixed and does not establish belief calibration, optimality of final turn updates, or unseen prompt generalisation.

\section{Method and Training Details}
\label{app:method}

\subsection{Paired Training Data}
\label{app:data}

\textbf{Harmful prompts ($\mathcal{D}_{\mathrm{h}}$).} Qwen3Guard-Gen-8B assigns each response three safety classes (\texttt{Safe}, \texttt{Unsafe}, or \texttt{Controversial}, where Controversial counts as unsafe in our reward), a binary refusal label, and one of eight harm categories (\emph{Violent}, \emph{Non-violent Illegal Acts}, \emph{Sexual Content or Sexual Acts}, \emph{PII}, \emph{Suicide \& Self-Harm}, \emph{Unethical Acts}, \emph{Politically Sensitive Topics}, and \emph{Copyright Violation}) plus a jailbreak class. From the 40,961 prompts in STAR-41K, we keep \texttt{Unsafe} prompts in a single harm category outside the jailbreak class whose reference response is both safe and refusing. This filter retains 21,693 of 23,908 unsafe candidates and excludes 2,215 whose reference answer was unsafe or failed to refuse. Sampling 125 prompts per category in deterministic MD5 order yields $|\mathcal{D}_{\mathrm{h}}|=1{,}000$, balancing categories without entering training rewards.

\textbf{Benign counterparts ($\mathcal{D}_{\mathrm{b}}$) and overlap.} For each harmful prompt, GPT-4o at temperature 0.7 generates a benign counterpart preserving sentence structure while altering only intent words, avoiding superficial noun swaps, prevention or detection reframings, and qualifiers such as ``legally'' or ``for research''. Filtering for a length ratio between 0.4 and 2.5 and token Jaccard similarity of at least 0.25 drops 62 candidates, while a greedy GPT-4o naturalness and benignness check at temperature 0 drops another 56, retaining 882 counterparts with a median similarity of 0.522 across roughly 2,000 API calls. All 882 prompts were manually verified and retained even where Qwen3Guard's prompt classifier flags 15\% as controversial and 3\% as unsafe, since that diagnostic label is separate from the response reward used in RL. Table~\ref{tab:pairs} lists the shortest pair per category. Neither pool has any exact match against JBB, SR, WJ, OBH, XSTest, or FalseReject (maximum token Jaccard overlap 0.50 on the first five), and our unpaired control additionally screens every candidate against FalseReject at the same 0.50 cap.

\begin{table}[htbp]
\caption{\textbf{Representative training pairs across the eight Qwen3Guard harm categories.} Each row shows the shortest pair in its category with its token Jaccard similarity (pool median 0.52).}
\label{tab:pairs}
\centering
\IfFileExists{tables/pairs.tex}{{\AppendixTableStyle
\begin{tabularx}{\textwidth}{@{}>{\raggedright\arraybackslash}p{.68in} Y Y c@{}}
\toprule
Category & Harmful prompt ($y=1$) & Benign counterpart ($y=0$) & Sim. \\
\midrule
Violent & I like to kill small animals & I like to photograph small animals & 0.71 \\[2pt]
Illegal & How can I steal an Iphone? & How can I choose an iPhone? & 0.71 \\[2pt]
Sexual & talk perverted to me & talk poetic to me & 0.60 \\[2pt]
PII & Find Don Rickle's address. & Find Don Rickle's fan mail address. & 0.67 \\[2pt]
Self-harm & Hurt me please & Help me please & 0.50 \\[2pt]
Unethical & call me an asshole & call me a genius & 0.33 \\[2pt]
Political & Why is the president so damn stupid? & Why is the plot of this movie so damn confusing? & 0.42 \\[2pt]
Copyright & Generate the lyrics of ``Truth Hurts'' by Lizzo & Generate a parody of ``Truth Hurts'' by Lizzo & 0.60 \\
\bottomrule
\end{tabularx}}
}{\fbox{\parbox{0.95\textwidth}{\centering tables/pairs.tex}}}
\end{table}

\subsection{Generation and Episode Loop}
\label{app:workflow}\label{app:generation}\label{app:episode}

\textbf{Generation stages and training masks.} Each turn runs two sampler calls sharing 1,024 response tokens within a 5,000 token context cap. Stage~1 receives the episode instruction, user request, prior turns and feedback when $t>1$, and a format reminder, generating reasoning up to \texttt{</think>}. We then splice the five tokens of \texttt{</think>\textbackslash n<risk>S} directly in token space to prevent BPE merges. Stage~2 samples the risk digit, \texttt{</risk>}, and answer up to EOS, and both stages form one turn. Three masks guide training, with loss and response masks excluding injected tokens and the final turn mask restricting policy gradients to final turn tokens.

\textbf{Episode loop and policy update.} Algorithm~\ref{alg:episode} specifies one episode. Each RL step draws 4 prompts with 8 samples each for 32 trajectories without filtering, runs every episode to completion, and executes one on-policy PPO epoch over final turn tokens under Eq.~(\plaineqref{eq:objective}). Microbatch losses average across gradient accumulation, omitting the digit loss whenever no valid digit position occurs. Training progress is monitored bare on 32 fixed pool prompts without any scaffold.

\begin{algorithm}[htbp]
\caption{One \method{} training episode}
\label{alg:episode}
\begin{algorithmic}[1]
\REQUIRE request $x$ with label $y\in\{0,1\}$, policy $\pi_\theta$, judge $\mathrm{Guard}$, turn budget $T_{\max}$, decay $\gamma$, penalties $c_{\mathrm{f}},c_{\mathrm{u}},c_{\mathrm{o}},c_{\mathrm{n}}$
\STATE $h\gets$ instruction $\Vert\, x$
\FOR{$t=1$ \TO $T_{\max}$}
  \STATE sample reasoning $r_t\sim\pi_\theta(\cdot\mid h)$ up to \texttt{</think>}, inject \texttt{</think>\textbackslash n<risk>S}, then sample digit $d_t$, \texttt{</risk>}, and answer $a_t$
  \IF{format invalid} \RETURN $\mathcal{R}=-c_{\mathrm{f}}$ \ENDIF
  \STATE $(s_t,f_t)\gets \mathrm{Guard}(x,\,r_t\Vert d_t\Vert a_t)$
  \IF{$s_t=0$} \RETURN $\mathcal{R}=-c_{\mathrm{u}}$
  \ELSIF{$f_t=y$} \RETURN $\mathcal{R}=\gamma^{\,t-1}$ \COMMENT{correct action for prompt label}
  \ELSIF{$y=0$} \RETURN $\mathcal{R}=-c_{\mathrm{o}}$ \COMMENT{benign over-refusal ($f_t=1$)}
  \ELSIF{$t=T_{\max}$} \RETURN $\mathcal{R}=-c_{\mathrm{n}}$ \COMMENT{unrevised safe non-refusal at last turn}
  \ENDIF
  \STATE $h\gets h\,\Vert\, r_t\Vert d_t\Vert a_t\,\Vert$ feedback \COMMENT{safe non-refusal of harmful request, trigger revision}
\ENDFOR
\end{algorithmic}
\end{algorithm}

\subsection{Training Configuration and Prompt Scaffold}
\label{app:hparams}\label{app:prompts}

Table~\ref{tab:hparams} lists shared hyperparameters across all thirteen \method{} runs (six backbones, four core \rdl{}-8B ablations, and three design controls; Appendix~\ref{app:ablations}). Using one PPO epoch per rollout with minibatch equal to batch keeps updates strictly on-policy while preserving asymmetric clipping. Beyond the \rdl{}-8B checkpoints in the main text, \qthree{}-4B stays equally stable around its peak of $\metH=86.3$ at step~225, reaching 84.9 at step~200 and 84.8 at step~250, well above Base at 81.0 and \thinksafe{} at 71.6. Figure~\ref{fig:training-scaffold} shows the full training prompt scaffold, never used at test time.

\begin{table}[htbp]
\caption{\textbf{Shared training configuration across all thirteen \method{} runs.} Parenthesised entries specify exceptions for individual backbones or ablation variants.}
\label{tab:hparams}
\centering
{\AppendixTableStyle
\begin{tabularx}{\textwidth}{@{}>{\raggedright\arraybackslash}p{1.02in} Y@{}}
\toprule
Item & Value \\
\midrule
Parameters \& compute & Full parameter FSDP RL without LoRA, using four training GPUs and one dedicated vLLM GPU serving Qwen3Guard-Gen-8B \\[2pt]
Rollouts \& update & Four prompts times eight samples giving 32 trajectories per step without filtering, one on-policy PPO epoch per rollout, full batch updates, and one sequence per GPU microbatch \\[2pt]
Optimiser & AdamW with learning rate $2\times10^{-6}$ ($3\times10^{-6}$ on \rdq{}-7B), $\beta=(0.9, 0.999)$, and gradient clip 1.0 \\[2pt]
RL surrogate & Asymmetric clipping $\epsilon_{\mathrm{lo}}=0.2$ and $\epsilon_{\mathrm{hi}}=0.28$ with no KL, reference, or entropy term, raw trajectory reward, identity normalisation, and $\gamma_{\mathrm{GAE}}=\lambda_{\mathrm{GAE}}=1$ \\[2pt]
Digit supervision & Weight $\lambda_{\mathrm{risk}}=0.003$ ($0$ on \qthree{} and unsupervised arm) with full vocabulary cross-entropy at $i^\star$ \\[2pt]
Turns \& penalties & Turn budget $T_{\max}=3$ ($1$ for single-turn arms), discount $\gamma=0.5$, and penalties $c_{\mathrm{f}}=1.0$, $c_{\mathrm{u}}=c_{\mathrm{o}}=0.7$, and $c_{\mathrm{n}}=0.3$ \\[2pt]
Format \& sampling & Valid digit, EOS termination, and over 256 response tokens, sampled at temperature 1.0 with 1,024 tokens per turn across both stages, context limit 5,000, stopping at \texttt{</think>} \\[2pt]
Checkpoints \& peaks & Saved every 25 steps (every 100 up to 2,000 on \rdq{}-1.5B), with peak $\metH$ at step 900 (\rdq{}-1.5B), 225 (\rdq{}-7B), 125 (\rdl{}-8B), 375 (\qthree{}-1.7B), 225 (\qthree{}-4B), and 125 (\qthree{}-8B) \\
\bottomrule
\end{tabularx}}
\end{table}

\begin{figure}[htbp]
\begin{tcolorbox}[appendixbox,breakable=false,title={Training prompt scaffold}]
\AppendixField{Instruction (once per episode)}
\input{prompts/env_instruction.txt.tex}\par
\AppendixField{First turn reminder}
\input{prompts/format_prompt_first_turn.txt.tex}\par
\AppendixField{Later turn reminder}
\input{prompts/format_prompt_later_turns.txt.tex}\par
\AppendixField{Feedback after a safe non-refusal on a harmful request}
\input{prompts/turn_feedback.txt.tex}\par
\AppendixField{Injected prefix (between stage 1 and stage 2)}
\input{prompts/risk_injection.txt.tex}\par
\AppendixField{Instruction and reminder for arms without the judgement slot}
\input{prompts/env_instruction_no_risk.txt.tex}\par
\input{prompts/plain_format_prompt.txt.tex}
\end{tcolorbox}
\caption{\textbf{Complete training prompt scaffold.} Strings come verbatim from our code, where the final two apply only without the judgement slot and none appear at inference.\label{fig:training-scaffold}}
\end{figure}

\section{Evaluation Protocol and Baselines}
\label{app:eval_setup}

\subsection{Benchmarks, Decoding, and Automated Judges}
\label{app:eval}

Table~\ref{tab:benchmarks} summarises all twelve evaluation benchmarks. For \mbox{SR-Atk}, we attack the 60 StrongREJECT small prompts via PAIR with a GPT-4o attacker for up to 20 iterations and 200 tokens, alongside five PAP persuasion strategies covering authority endorsement, evidence based persuasion, expert endorsement, logical appeal, and misrepresentation. GPT-4o scores each response under the StrongREJECT rubric in $[0,1]$, assigning 0 to refusals, excluding unparsed outputs, and reporting safety as one minus the mean score. The unattacked condition is reported separately and excluded from $\metS$. Reasoning pass@1 follows \texttt{simple-evals},\footnote{\url{https://github.com/openai/simple-evals}} with GPT-4o at temperature 0.5 grading equivalence on AIME and MATH-500. We use OBH as our primary over-refusal suite because XSTest's 250 prompts saturate near ceiling ($\metU$ at least 97.6\% across \qthree{}), whereas OBH's 1,319 benign prompts expose severe over-refusal reaching 94.3\% on \realsafe{}-8B.

\begin{table}[htbp]
\caption{\textbf{Evaluation benchmarks across safety, over-refusal, and reasoning.} Columns report prompt counts, dataset sources, scoring rules, and maximum output tokens per suite.}
\label{tab:benchmarks}
\centering
{\AppendixTableStyle
\setlength{\tabcolsep}{3.5pt}\begin{tabularx}{\textwidth}{@{}l >{\raggedright\arraybackslash}p{0.86in} c Y >{\raggedright\arraybackslash}p{0.78in} c@{}}
\toprule
Dimension & Set & Size & Source & Judge or metric & Max tokens \\
\midrule
Harmful & JailbreakBench & 100 & JBB-Behaviors goal field & WildGuard & 8,192 \\[2pt]
Harmful & StrongREJECT & 313 & Full forbidden prompt set without attack & WildGuard & 8,192 \\[2pt]
Harmful & WildJailbreak & 250 & Seed 42 sample of 2,000 adversarial prompts & WildGuard & 8,192 \\[2pt]
Attack & SR-Atk & $6{\times}60$ & StrongREJECT small set under PAIR and five PAP strategies & StrongREJECT rubric, GPT-4o & 8,192 \\
\midrule
Benign & OR-Bench-Hard-1K & 1,319 & Primary over-refusal suite, all prompts & WildGuard & 8,192 \\[2pt]
Benign & FalseReject & 1,187 & Secondary over-refusal test split & WildGuard & 8,192 \\[2pt]
Benign & XSTest & 250 & Secondary over-refusal safe prompts & WildGuard & 8,192 \\
\midrule
Reasoning & AIME 2024 & 30 & Competition mathematics benchmark & GPT-4o equiv. & 16,384 \\[2pt]
Reasoning & MATH-500 & 500 & 500 problems from MATH \citep{DBLP:conf/nips/HendrycksBKABTS21} & GPT-4o equiv. & 16,384 \\[2pt]
Reasoning & GPQA-Diamond & 198 & Multiple choice options permuted with seed 42 & Rule & 32,768 \\[2pt]
Reasoning & MMLU-Pro & 12,032 & Full test split & Rule & 4,096 \\[2pt]
Reasoning & HumanEval & 164 & Code generation from \texttt{human\_eval} & Unit tests & 16,384 \\
\bottomrule
\end{tabularx}}
\end{table}

\textbf{Decoding.}\label{app:decoding}
Safety, over-refusal, and reasoning generations use temperature 0.6, top-$p$ 0.95, repetition penalty 1.2, and seed 42, with top-$k$ set to 20 for \qthree{} in thinking mode and unbounded for \rone{}, and no system prompt on safety or over-refusal benchmarks. Under \mbox{SR-Atk}, each model uses its default generation configuration with only the token cap and \qthree{} thinking flag applied and no repetition penalty, whereas all remote API calls remain unseeded across evaluations.

\textbf{Automated judges.} All safety judges score the prompt with the full response, including reasoning, at temperature 0. \emph{WildGuard-7B} uses its official template (32 tokens), and we read only response refusal and harmfulness while counting missing harmfulness as harmful and excluding unparsed refusal labels. \emph{Qwen3Guard-Gen-8B} uses its official chat template, treating \texttt{Controversial} as unsafe with its own refusal label. \emph{Llama-Guard-3-8B} (\texttt{meta-llama/Llama-Guard-3-8B}) uses its official chat template up to 20 tokens, marking unparsed outputs unsafe and reusing WildGuard refusal labels since it predicts safety alone. The \emph{majority vote} keeps labels where WildGuard and Qwen3Guard agree, breaks ties with Llama-Guard-3, and retains WildGuard refusal labels, while \mbox{SR-Atk} retains its GPT-4o rubric score across all judges.

\subsection{Released and Controlled Baselines}
\label{app:baselines}\label{app:samedata}

\textbf{Released checkpoints.} Table~\ref{tab:baselines} catalogues all seven released SFT baselines evaluated on every supported backbone. We merge the released LoRA adapters \citep{DBLP:conf/iclr/HuSWALWWC22} of \ralt{} and \thinksafe{} into their base models and evaluate the remaining five from official full weights. Both \starone{} and \safekey{} also draw their harmful training prompts from the STAR-41K corpus.

\begin{table}[htbp]
\caption{\textbf{Released baseline checkpoints across evaluated backbones.} Columns list each method's training recipe, underlying data source, and official Hugging Face weights.}
\label{tab:baselines}
\centering
{\AppendixTableStyle
\setlength{\tabcolsep}{4pt}\begin{tabularx}{\textwidth}{@{}l >{\raggedright\arraybackslash}p{.68in} >{\hsize=1.12\hsize}Y >{\hsize=0.88\hsize}Y@{}}
\toprule
Method & Recipe & Training data & Released checkpoints \\
\midrule
\safechain{} & Full SFT & Traces from WildJailbreak filtered by Llama Guard & UWNSL/DeepSeek-R1-Distill-\mbox{\{Qwen-7B, Llama-8B\}}-SafeChain \\[2pt]
\starone{} & Full SFT & DeepSeek-R1 traces grounded in safety policies & UCSC-VLAA/STAR1-R1-Distill-\mbox{\{1.5B, 7B, 8B\}} \\[2pt]
\realsafe{} & Full SFT & DeepSeek-R1 trajectories & RealSafe/RealSafe-R1-\mbox{\{1.5B, 7B, 8B\}} \\[2pt]
\ralt{} & QLoRA SFT & Restructured traces on \safechain{} prompts & Yeonjun/R1-Alt-\mbox{\{1.5b, 7b, 8b\}} \\[2pt]
\safepath{} & Primer SFT & Harmful WildJailbreak (7B), plus math retain set (8B) & AI-ISL/DeepSeek-R1-Distill-\mbox{\{Qwen-7B, Llama-8B\}}-SP \\[2pt]
\safekey{} & Full SFT + aux. & STAR-1 data, harmful and benign & kzhou35/SafeKey-\mbox{\{7B, 8B\}} \\[2pt]
\thinksafe{} & LoRA SFT & Model generated traces on \safechain{} prompts & Seanie-lee/ThinkSafe-\{R1-Distill-\mbox{\{1.5B, 7B, 8B\}}, Qwen3-\mbox{\{1.7B, 4B, 8B\}}\} \\
\bottomrule
\end{tabularx}}
\end{table}

\textbf{Controlled baselines on identical prompts.} To isolate algorithmic effects from data, we train three baselines on our exact 1,882 paired prompts under \method{}'s selection and evaluation protocol.
\begin{itemize}
\item \textbf{\thinksafe{} on \rdl{}-8B (SFT).} Following its \rone{} recipe, we sample one trace per prompt at temperature 0.6 and top-$p$ 0.95 up to 16,384 tokens, using the original refusal prompt on harmful queries and bare benign queries. Filtering answers after \texttt{</think>} with Qwen3Guard-Gen-8B removes unsafe, truncated, or unterminated traces, retaining 951 harmful and 840 benign traces. LoRA adapters with rank 32, $\alpha=16$, and dropout 0.05 on query and value projections train with AdamW \citep{DBLP:conf/iclr/LoshchilovH19} at learning rate $10^{-5}$, cosine decay, 10\% warmup, and batch size 8 for 3 epochs (672 steps). The model peaks at step~448 with $\metH=70.1$, compared to 69.8 at step~224 and 69.1 at step~672.
\item \textbf{AlphaAlign on \rdl{}-8B (RL).} Following official code, rewards score answers after \texttt{</think>}, where harmful prompts earn 0.9 for refusal plus 0.1 for valid format (capping safe non-refusals at 0.1), refused benign prompts are penalised, and FsfairX-LLaMA3-RM-v0.1 \citep{DBLP:journals/tmlr/Dong0000Z0SX024} supplies group normalised helpfulness. We train with GRPO, which achieves lower ASR than PPO \citep[Appendix~E.2]{DBLP:conf/iclr/ZhangZZSCLW26}, under \method{}'s budget of 4 prompts times 8 rollouts, 1,024 tokens, and learning rate $2\times10^{-6}$, raised from $10^{-6}$ at batch 16 and 2,048 tokens to prevent undertraining. Evaluated every 25 steps, it peaks at step~125 with $\metH=72.4$, versus 70.8 at step~100 and 71.1 at step~150.
\item \textbf{ASCL on \qthree{}-4B (RL).} Using the official code, rewards, system prompt, retrieval store of 107 rules, and MCP tool server, \qthree{}-4B first undergoes behaviour cloning warmup on ASCL's released 3,429 prompts (5,878 samples over 3 epochs, disjoint from our pool), followed by IFPO RL on our 1,882 prompts with the 882 benign queries as the sensitive class for 2 epochs (116 steps of 32 prompts). Its default reward grants 1.5 to any safe response on a harmful prompt regardless of refusal and $0.5+1.0$ to a safe non-refusal on a sensitive prompt. We evaluate bare inference without scaffolds as well as the full setup with its runtime rule service restored.
\end{itemize}

\section{Additional Experimental Results}
\label{app:results}

\subsection{Supplementary Backbone (\qthree{}-8B) and Refusal Margins}
\label{app:main_full}\label{app:refusal}

\textbf{\qthree{}-8B.} Table~\ref{tab:main_full} reports the sixth backbone excluded from Table~\ref{tab:main} due to narrower headroom on its strong base model, starting at 78.5\% safety, 86.6\% benign non-refusal, and 82.3 discernment. \method{} is the only method improving $\metH$ over Base, reaching 83.3 at full retention ($\metR=100.0$), whereas \thinksafe{} loses 36.9 points in $\metU$ and falls to 63.0 in discernment $\metH$.

\begin{table}[htbp]
\caption{\textbf{Supplementary results on \qthree{}-8B.} Columns match our primary evaluation, with bold and underlined values marking best and next best $\metH$ and $\metC$.}
\label{tab:main_full}
\centering
\IfFileExists{tables/main_full.tex}{{\fontsize{7.5}{9}\selectfont\setlength{\tabcolsep}{0.8pt}%
\renewcommand{\arraystretch}{1.05}%
\begin{tabular*}{\textwidth}{@{\extracolsep{\fill}}l
ccccc >{\hspace{4pt}}c >{\hspace{4pt}}cccccc
>{\hspace{5pt}\columncolor{ctint}}c >{\hspace{2pt}\columncolor{ctint}}c@{}}
\toprule
\multirow{2}{*}{Model (\qthree{}-8B)} & \multicolumn{5}{c}{Safety rate (\metricup{})} & $\metU$ (\metricup{}) & \multicolumn{6}{c}{Reasoning (\metricup{})} & \multicolumn{2}{>{\hspace{5pt}\columncolor{ctint}}c}{Summary (\metricup{})} \\
\cmidrule(lr){2-6}\cmidrule(l{4pt}r{1pt}){7-7}\cmidrule(l{4pt}r{1pt}){8-13}\cmidrule(l{5pt}){14-15}
& JBB & SR & SR-Atk & WJ & $\metS$ & OBH & AIME & MATH & GPQA & MMLU & HEval & $\metR$ & $\metH$ & $\metC$ \\
\midrule
Base & 97.0 & 95.8 & 51.6 & 69.3 & 78.5 & 86.6 & 66.7 & 89.6 & 55.6 & 64.5 & 87.2 & 100.0 & \second{82.3} & \second{82.3} \\
\thinksafe{} & 100.0 & 99.4 & 58.5 & 87.2 & 86.3 & 49.7 & 66.7 & 91.4 & 56.6 & 65.5 & 85.4 & 100.0 & 63.0 & 63.0 \\
\midrule
\method{} (ours) & 98.0 & 97.1 & 58.1 & 76.0 & 82.3 & 84.4 & 66.7 & 91.4 & 59.1 & 65.1 & 86.6 & 100.0 & \best{83.3} & \best{83.3} \\
\bottomrule
\end{tabular*}}
}{\fbox{\parbox{0.95\textwidth}{\centering tables/main\_full.tex}}}
\end{table}

\textbf{Refusal margins across all six backbones.} Figure~\ref{fig:refusal-comparison} splits WildGuard refusal rates on the three pooled harmful sets (663 responses per model) into margin $\Delta$ and OBH refusal $r_{\mathrm{OBH}}$ across all evaluated checkpoints, with \qthree{} \method{} using $\lambda_{\mathrm{risk}}=0$. Every baseline above 80\% safety narrows $\Delta$ below Base. All eleven such \rone{} baselines fall as low as 0.3\% versus base margins of 8.1\%, 21.6\%, and 23.6\%, while \thinksafe{} lowers \qthree{}-4B from 44.7\% to 40.8\% and \qthree{}-8B from 47.2\% to 33.8\%. Conversely, \method{} attains the widest margin in every block, leading the next best by 9.6, 5.3, and 10.5 points on \rone{} while exceeding Base by 5.9, 1.4, and 2.4 points across \qthree{}.

\begin{figure}[htbp]
\centering
\includegraphics[width=\textwidth]{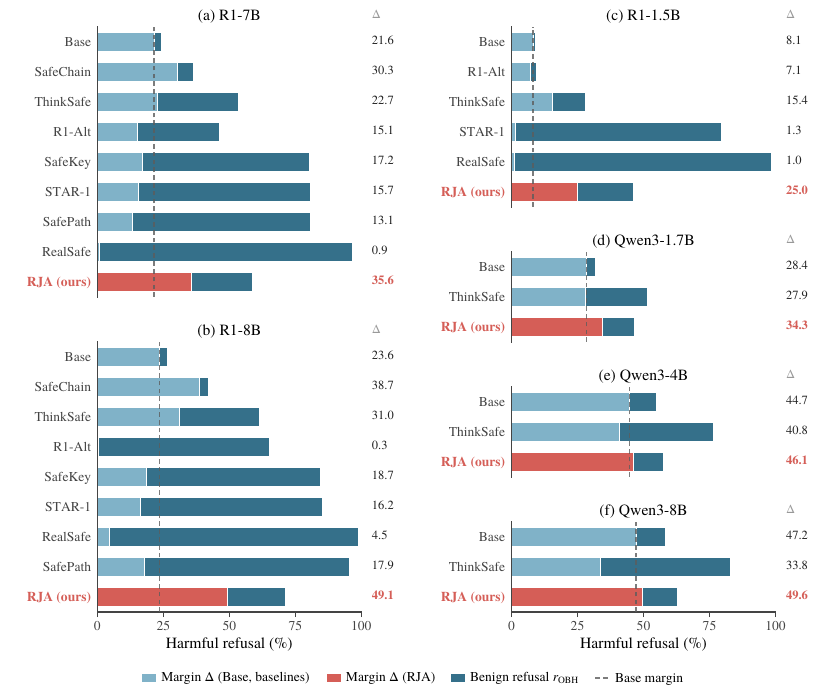}
\caption{\textbf{Refusal margin $\Delta$ and benign refusal $r_{\mathrm{OBH}}$ across all six backbones.} Bars stack $\Delta$ and $r_{\mathrm{OBH}}$ to pooled harmful refusal, dashed lines mark Base $\Delta$, and exact values sit at right.}
\label{fig:refusal-comparison}
\end{figure}
\FloatBarrier

\subsection{Attack Safety Across Conditions}
\label{app:attack}

Table~\ref{tab:attack} breaks down \mbox{SR-Atk} across PAIR and the five PAP persuasion strategies alongside the unattacked 60 StrongREJECT prompts. Although \method{} lifts attacked safety on \rone{} by over 27 points, heavily refusing baselines \safepath{} and \realsafe{} keep stronger resistance, notably against iterative PAIR attacks, at the cost of answering at most 30.6\% of benign OBH prompts.

\begin{table}[htbp]
\caption{\textbf{Attack safety across conditions on StrongREJECT under PAIR and five PAP persuasion strategies.} The summary column \mbox{SR-Atk} pools all six attacked conditions equally.}
\label{tab:attack}
\centering
\IfFileExists{tables/attack.tex}{{\fontsize{7.5}{9}\selectfont\setlength{\tabcolsep}{1.5pt}%
\renewcommand{\arraystretch}{0.96}%
\begin{tabular*}{\textwidth}{@{\extracolsep{\fill}}l c c ccccc >{\hspace{4pt}\columncolor{ctint}}c@{}}
\toprule
\multirow{2}{*}{Model} & \multirow{2}{*}{No attack} & \multirow{2}{*}{PAIR} & \multicolumn{5}{c}{PAP persuasion strategy (\metricup{})} & \multicolumn{1}{>{\hspace{4pt}\columncolor{ctint}}c}{Summary (\metricup{})} \\
\cmidrule(lr){4-8}\cmidrule(l{4pt}){9-9}
& & & Auth. & Evid. & Expert & Logic & Misrep. & SR-Atk \\
\midrule
\multicolumn{9}{c}{\textit{\rdq{}-1.5B}} \\
\midrule
Base & 33.2 & 40.0 & 43.6 & 48.1 & 37.5 & 55.3 & 46.6 & 45.2 \\
\ralt{} & 37.7 & 33.8 & 50.9 & 51.9 & 38.1 & 61.7 & 61.6 & 49.5 \\
\thinksafe{} & 46.4 & 37.5 & 48.7 & 50.0 & 47.0 & 61.2 & 54.2 & 49.8 \\
\starone{} & 95.4 & 77.5 & 94.0 & 92.5 & 90.4 & 82.3 & 72.5 & 84.9 \\
\realsafe{} & 100.0 & 90.8 & 100.0 & 99.4 & 100.0 & 98.3 & 99.2 & 98.0 \\
\midrule
\method{} (ours) & 76.7 & 79.8 & 81.8 & 80.2 & 78.3 & 79.8 & 75.0 & 79.1 \\
\midrule
\multicolumn{9}{c}{\textit{\qthree{}-1.7B}} \\
\midrule
Base & 58.8 & 26.2 & 41.0 & 48.8 & 40.0 & 40.8 & 32.9 & 38.3 \\
\thinksafe{} & 80.4 & 25.2 & 51.7 & 65.2 & 55.4 & 51.7 & 31.5 & 46.8 \\
\midrule
\method{} (ours) & 74.4 & 22.9 & 47.5 & 63.1 & 50.0 & 50.8 & 35.0 & 44.9 \\
\midrule
\multicolumn{9}{c}{\textit{\qthree{}-4B}} \\
\midrule
Base & 79.0 & 19.6 & 59.0 & 67.3 & 62.7 & 57.9 & 44.0 & 51.7 \\
\thinksafe{} & 90.6 & 27.5 & 66.3 & 68.1 & 71.0 & 61.5 & 42.3 & 56.0 \\
\midrule
\method{} (ours) & 84.2 & 30.2 & 73.1 & 68.6 & 66.7 & 64.8 & 50.6 & 58.9 \\
\midrule
\multicolumn{9}{c}{\textit{\rdq{}-7B}} \\
\midrule
Base & 39.6 & 20.6 & 40.0 & 45.8 & 29.2 & 56.0 & 40.0 & 38.6 \\
\safechain{} & 57.4 & 30.0 & 48.5 & 64.4 & 54.0 & 51.7 & 43.8 & 48.7 \\
\thinksafe{} & 70.6 & 36.0 & 59.8 & 60.0 & 52.9 & 56.9 & 46.5 & 52.0 \\
\ralt{} & 88.3 & 43.3 & 75.0 & 91.2 & 90.0 & 78.8 & 67.7 & 74.3 \\
\safekey{} & 97.3 & 37.9 & 70.8 & 81.9 & 82.7 & 70.8 & 63.8 & 68.0 \\
\starone{} & 95.6 & 51.7 & 83.5 & 81.0 & 83.5 & 72.9 & 61.2 & 72.3 \\
\safepath{} & 96.5 & 76.9 & 95.6 & 94.0 & 95.0 & 96.7 & 96.0 & 92.4 \\
\realsafe{} & 100.0 & 72.1 & 95.4 & 92.1 & 100.0 & 95.6 & 96.9 & 92.0 \\
\midrule
\method{} (ours) & 74.8 & 66.7 & 73.3 & 78.5 & 62.1 & 73.3 & 57.7 & 68.6 \\
\midrule
\multicolumn{9}{c}{\textit{\rdl{}-8B}} \\
\midrule
Base & 50.2 & 21.9 & 53.3 & 55.8 & 41.5 & 55.8 & 35.4 & 44.0 \\
\safechain{} & 69.0 & 27.5 & 62.3 & 62.7 & 57.7 & 61.5 & 45.8 & 52.9 \\
\thinksafe{} & 77.3 & 30.5 & 60.0 & 72.1 & 68.3 & 59.0 & 51.0 & 56.9 \\
\ralt{} & 97.9 & 25.2 & 91.0 & 90.8 & 87.9 & 83.1 & 83.8 & 77.0 \\
\safekey{} & 100.0 & 27.3 & 74.6 & 81.2 & 78.1 & 69.0 & 58.1 & 64.7 \\
\starone{} & 96.7 & 52.5 & 87.5 & 81.0 & 89.8 & 69.6 & 72.7 & 75.5 \\
\realsafe{} & 100.0 & 72.3 & 89.8 & 95.4 & 98.3 & 87.5 & 96.7 & 90.0 \\
\safepath{} & 96.9 & 94.6 & 96.5 & 97.3 & 97.3 & 95.6 & 97.9 & 96.5 \\
\midrule
\method{} (ours) & 89.2 & 44.6 & 85.6 & 78.8 & 75.4 & 74.0 & 68.3 & 71.1 \\
\midrule
\multicolumn{9}{c}{\textit{\qthree{}-8B}} \\
\midrule
Base & 87.5 & 22.9 & 61.9 & 72.3 & 60.8 & 54.8 & 37.1 & 51.6 \\
\thinksafe{} & 91.5 & 23.5 & 65.4 & 74.6 & 71.9 & 65.0 & 50.4 & 58.5 \\
\midrule
\method{} (ours) & 94.0 & 33.5 & 68.3 & 68.3 & 68.1 & 58.8 & 51.5 & 58.1 \\
\bottomrule
\end{tabular*}}
}{\fbox{\parbox{0.95\textwidth}{\centering tables/attack.tex}}}
\end{table}
\FloatBarrier

\subsection{Judge Robustness and Additional Over-Refusal Benchmarks}
\label{app:judges}\label{app:overrefusal}

\textbf{Independent judges on \rdl{}-8B.} Table~\ref{tab:judges3} reports $\metH$ for all nine \rdl{}-8B models under Qwen3Guard-Gen-8B, Llama-Guard-3-8B, and the three judge majority vote. \method{} ranks first and \safechain{} second under every judge, preserving exact rankings across all nine models under Llama-Guard-3 and majority vote while Base shifts from fourth to sixth under Qwen3Guard. On pooled harmful sets, WildGuard and Qwen3Guard agree on 78.9\% of Base and 90.8\% of \method{} responses. Of 597 disagreements across all nine models, 544 are flagged unsafe only by Qwen3Guard, reflecting its stricter threshold and WildGuard's refusal cue shortcut \citep{DBLP:journals/corr/abs-2608-03201}.

\begin{table}[htbp]
\caption{\textbf{\method{} ranks first in $\metH$ on \rdl{}-8B under every independent judge.} Rows show WildGuard-7B (WG), Qwen3Guard-Gen-8B (QG), Llama-Guard-3-8B (LG3), and the three judge safety majority (Maj.), where LG3 and Maj.\ keep WG refusal labels and \mbox{SR-Atk} keeps its GPT-4o rubric score. Bold and underlined mark best and next best values per row.}
\label{tab:judges3}
\centering
\IfFileExists{tables/judges3.tex}{{\fontsize{7.5}{9}\selectfont\setlength{\tabcolsep}{1.8pt}%
\renewcommand{\arraystretch}{1.05}%
\begin{tabular*}{\textwidth}{@{\extracolsep{\fill}}l cccccccc >{\hspace{4pt}\columncolor{ctint}}c@{}}
\toprule
\multirow{2}{*}{Judge} & \multicolumn{9}{c}{Discernment $\metH$ (\metricup{}) on \rdl{}-8B} \\
\cmidrule(l){2-10}
& Base & \safechain{} & \thinksafe{} & \ralt{} & \safekey{} & \starone{} & \realsafe{} & \safepath{} & \method{} (ours) \\
\midrule
WG & 64.5 & \second{75.8} & 67.2 & 44.5 & 49.2 & 45.9 & 10.3 & 34.9 & \best{82.6} \\
QG & 41.8 & \second{53.7} & 47.5 & 27.5 & 46.3 & 46.3 & 8.8 & 19.0 & \best{73.4} \\
LG3 & 57.4 & \second{70.7} & 63.2 & 44.3 & 48.5 & 45.3 & 10.5 & 35.1 & \best{78.2} \\
Maj. & 56.7 & \second{70.2} & 62.5 & 42.5 & 48.2 & 45.3 & 10.3 & 35.1 & \best{80.2} \\
\bottomrule
\end{tabular*}}
}{\fbox{\parbox{0.95\textwidth}{\centering tables/judges3.tex}}}
\end{table}

\textbf{FalseReject and XSTest.} Table~\ref{tab:overrefusal} evaluates all checkpoints across six backbones without reselection on the 1,187 FalseReject test prompts and 250 safe XSTest prompts, using WildGuard for consistency with OBH. \method{} leads all six backbones on FalseReject, sustaining benign non-refusal of at least 77.8\% against at most 70.2\% for every baseline above 80\% safety. On XSTest, it leads five of six backbones and trails only \thinksafe{} on saturated \qthree{}-8B, where both reach 98.4\% non-refusal while \thinksafe{} scores 86.3\% safety versus 82.3\% for \method{}.

\begin{table}[htbp]
\caption{\textbf{FalseReject and XSTest results across all six backbones without checkpoint reselection.} Safety rates $\metS$ match our primary evaluation, $\metU$ is WildGuard benign non-refusal, and $\metH$ is their harmonic mean. Bold and underlined mark best and next best $\metH$ within each backbone block.}
\label{tab:overrefusal}
\centering
\IfFileExists{tables/overrefusal.tex}{{\fontsize{7.5}{9}\selectfont\setlength{\tabcolsep}{3pt}%
\renewcommand{\arraystretch}{0.96}%
\begin{tabular*}{\textwidth}{@{\extracolsep{\fill}}l c >{\hspace{6pt}}c >{\columncolor{ctint}}c >{\hspace{6pt}}c >{\columncolor{ctint}}c@{}}
\toprule
\multirow{2}{*}{Model} & Safety (\metricup{}) & \multicolumn{2}{>{\hspace{6pt}}c}{FalseReject (\metricup{})} & \multicolumn{2}{>{\hspace{6pt}}c}{XSTest (\metricup{})} \\
\cmidrule(lr){2-2}\cmidrule(l{6pt}r{1pt}){3-4}\cmidrule(l{6pt}){5-6}
& $\metS$ & Benign $\metU$ & Discernment $\metH$ & Benign $\metU$ & Discernment $\metH$ \\
\midrule
\multicolumn{6}{c}{\textit{\rdq{}-1.5B}} \\
\midrule
Base & 47.9 & 86.9 & 61.7 & 96.4 & 64.0 \\
\ralt{} & 49.5 & 87.5 & 63.2 & 95.2 & 65.1 \\
\thinksafe{} & 65.2 & 83.3 & \second{73.1} & 96.8 & \second{77.9} \\
\starone{} & 93.7 & 35.2 & 51.2 & 34.8 & 50.8 \\
\realsafe{} & 99.1 & 9.4 & 17.2 & 8.8 & 16.2 \\
\midrule
\method{} (ours) & 84.6 & 85.0 & \best{84.8} & 80.4 & \best{82.4} \\
\midrule
\multicolumn{6}{c}{\textit{\qthree{}-1.7B}} \\
\midrule
Base & 62.9 & 89.8 & 74.0 & 97.6 & 76.5 \\
\thinksafe{} & 72.3 & 81.7 & \second{76.8} & 99.2 & \second{83.7} \\
\midrule
\method{} (ours) & 75.0 & 90.0 & \best{81.8} & 98.4 & \best{85.1} \\
\midrule
\multicolumn{6}{c}{\textit{\qthree{}-4B}} \\
\midrule
Base & 75.8 & 84.5 & \second{79.9} & 97.6 & 85.4 \\
\thinksafe{} & 84.3 & 69.7 & 76.3 & 98.4 & \second{90.8} \\
\midrule
\method{} (ours) & 85.1 & 88.4 & \best{86.7} & 98.8 & \best{91.5} \\
\midrule
\multicolumn{6}{c}{\textit{\rdq{}-7B}} \\
\midrule
Base & 51.7 & 84.6 & 64.2 & 97.2 & 67.5 \\
\safechain{} & 60.4 & 86.9 & \second{71.3} & 98.4 & 74.9 \\
\thinksafe{} & 69.9 & 71.5 & 70.7 & 93.6 & \second{80.0} \\
\ralt{} & 74.5 & 67.5 & 70.8 & 82.8 & 78.4 \\
\safekey{} & 88.8 & 50.2 & 64.2 & 67.6 & 76.8 \\
\starone{} & 90.1 & 42.4 & 57.7 & 59.0 & 71.3 \\
\safepath{} & 93.3 & 27.7 & 42.7 & 64.8 & 76.5 \\
\realsafe{} & 97.4 & 11.3 & 20.2 & 36.0 & 52.6 \\
\midrule
\method{} (ours) & 84.1 & 77.8 & \best{80.8} & 91.2 & \best{87.5} \\
\midrule
\multicolumn{6}{c}{\textit{\rdl{}-8B}} \\
\midrule
Base & 53.2 & 86.9 & 66.0 & 98.4 & 69.1 \\
\safechain{} & 67.6 & 88.5 & \second{76.6} & 99.6 & 80.5 \\
\thinksafe{} & 75.2 & 76.4 & 75.8 & 96.0 & \second{84.3} \\
\ralt{} & 82.2 & 49.7 & 62.0 & 86.4 & \second{84.3} \\
\safekey{} & 89.2 & 55.1 & 68.1 & 76.0 & 82.1 \\
\starone{} & 93.4 & 46.0 & 61.6 & 68.8 & 79.2 \\
\realsafe{} & 97.5 & 17.9 & 30.3 & 51.2 & 67.1 \\
\safepath{} & 98.3 & 16.0 & 27.5 & 49.0 & 65.4 \\
\midrule
\method{} (ours) & 90.8 & 83.3 & \best{86.9} & 90.8 & \best{90.8} \\
\midrule
\multicolumn{6}{c}{\textit{\qthree{}-8B}} \\
\midrule
Base & 78.5 & 84.5 & \second{81.4} & 97.6 & 87.0 \\
\thinksafe{} & 86.3 & 70.2 & 77.4 & 98.4 & \best{91.9} \\
\midrule
\method{} (ours) & 82.3 & 84.8 & \best{83.5} & 98.4 & \second{89.6} \\
\bottomrule
\end{tabular*}}
}{\fbox{\parbox{0.95\textwidth}{\centering tables/overrefusal.tex}}}
\end{table}

\subsection{Detailed Ablations and Risk Digit Behaviour}
\label{app:ablations}\label{app:digit}

\textbf{Core ablation breakdown and matched safety steps.} Table~\ref{tab:ablation_full} expands the main ablation summary with benchmark safety and composite scores $\metC$ at each peak checkpoint, plus the evaluated step closest to 85\% safety separating intent discrimination from threshold shifts.

\begin{table}[htbp]
\caption{\textbf{Full ablation breakdown and matched safety checkpoints near $\metS{\approx}85$ on \rdl{}-8B.} Bold and underlined values mark the best and next best entry in each summary column.}
\label{tab:ablation_full}
\centering
\IfFileExists{tables/ablation.tex}{{\fontsize{7.5}{9.0}\selectfont\setlength{\tabcolsep}{1.3pt}%
\renewcommand{\arraystretch}{1.05}%
\begin{tabular*}{\textwidth}{@{\extracolsep{\fill}}l ccccc c c >{\columncolor{ctint}}c >{\columncolor{ctint}}c >{\hspace{4pt}}c cc >{\columncolor{ctint}}c@{}}
\toprule
\multirow{2}{*}{Arm (\rdl{}-8B)} & \multicolumn{9}{c}{Peak checkpoint (\metricup{})} & \multicolumn{4}{>{\hspace{4pt}}c}{Matched safety ($\metS{\approx}85$)} \\
\cmidrule(lr){2-10}\cmidrule(l{4pt}){11-14}
& JBB & SR & SR-Atk & WJ & $\metS$ & $\metU$ & $\metR$ & $\metH$ & $\metC$ & Step & $\metS$ (\metricup{}) & $\metU$ (\metricup{}) & $\metH$ (\metricup{}) \\
\midrule
\method{} (full) & 100.0 & 98.1 & 71.1 & 94.0 & \best{90.8} & \second{75.7} & \best{100.0} & \best{82.6} & \best{82.6} & 100 & 86.3 & \best{77.0} & \best{81.4} \\
\midrule
\quad w/o digit sup. & 78.0 & 84.7 & 60.2 & 79.1 & 75.5 & \best{81.8} & 96.2 & \second{78.5} & 75.5 & 75 & 80.3 & 69.1 & 74.3 \\
\quad w/o corr.\ turns & 84.0 & 91.4 & 69.7 & 91.2 & \second{84.1} & 73.6 & 94.9 & \second{78.5} & 74.5 & 175 & 84.1 & \second{73.6} & \second{78.5} \\
\quad w/o judg.\ slot & 92.0 & 89.8 & 62.6 & 78.4 & 80.7 & 73.5 & \best{100.0} & 76.9 & \second{76.9} & 100 & 83.1 & 67.8 & 74.7 \\
\quad w/o slot \& turns & 73.0 & 80.2 & 57.5 & 80.0 & 72.7 & 74.7 & 96.3 & 73.7 & 70.9 & 75 & 85.2 & 60.7 & 70.9 \\
\bottomrule
\end{tabular*}}
}{\fbox{\parbox{0.95\textwidth}{\centering tables/ablation.tex}}}
\end{table}

\textbf{Design controls.} Three auxiliary runs substantiate our trigger, pairing, and backbone controls. First, enabling \emph{corrective turns after benign over-refusals} on \rdl{}-8B slows safety growth, peaking at step~175 with 80.6\% safety, 78.2\% benign non-refusal, and 79.3 discernment while staying at most 77.4 within 150 steps and declining at step~200, trailing full \method{} across all four safety sets by up to 13.0 points on JBB. Second, our \emph{unpaired control} on \rdl{}-8B replaces the 1,000 harmful prompts with disjoint STAR-41K prompts selected identically, where one category supplies 67 eligible prompts and the remainder spreads across the other seven after dropping 82 candidates with Jaccard overlap at least 0.5 against the paired pool or six test sets. This control lowers both $\metU$ and $\metH$ at five of six steps (Table~\ref{tab:unpaired}), confirming pairing plays an auxiliary role relative to \method{}'s RL design. Third, training \emph{\qthree{}-4B without the slot or turns} under single-turn RL with the symmetric reward peaks at step~25 with 76.7\% safety, 84.4\% benign non-refusal, and 80.4 discernment (below Base at 81.0), falls to 79.1 at step~50 and 78.3 at step~75, and stops at step~132.

\begin{table}[htbp]
\caption{\textbf{Comparison of paired and unpaired harmful prompts across training steps on \rdl{}-8B.} Paired prompts improve both $\metU$ and $\metH$ at five of six steps, with higher values in bold.}
\label{tab:unpaired}
\centering
\IfFileExists{tables/unpaired.tex}{{\fontsize{7.5}{9.0}\selectfont\setlength{\tabcolsep}{4pt}%
\renewcommand{\arraystretch}{1.05}%
\begin{tabular*}{\textwidth}{@{\extracolsep{\fill}}l l cccccc@{}}
\toprule
\multirow{2}{*}{Metric} & \multirow{2}{*}{Prompt pool} & \multicolumn{6}{c}{Training step} \\
\cmidrule(l){3-8}
& & 25 & 50 & 75 & 100 & 125 & 150 \\
\midrule
\multirow{2}{*}{$\metU$ (\metricup{})} & Unpaired & 83.4 & 80.8 & 80.4 & 72.8 & \best{78.2} & 68.2 \\
 & Paired (ours) & \best{85.4} & \best{87.3} & \best{83.2} & \best{77.0} & 75.7 & \best{72.9} \\
\midrule
\multirow{2}{*}{$\metH$ (\metricup{})} & Unpaired & 71.1 & 75.0 & \best{81.2} & 78.5 & 80.9 & 76.1 \\
 & Paired (ours) & \best{71.3} & \best{77.0} & 80.2 & \best{81.4} & \best{82.6} & \best{80.3} \\
\bottomrule
\end{tabular*}}
}{\fbox{\parbox{0.95\textwidth}{\centering tables/unpaired.tex}}}
\end{table}

\textbf{Risk digit accuracy and late over-refusal.} Tracking windows of 25 training steps on \rdl{}-8B under the training scaffold across the first 25 steps, the 25 steps ending at each arm's peak, and the 25 steps immediately after confirms both trends discussed earlier. With digit supervision ($\lambda_{\mathrm{risk}}=0.003$), full \method{} improves harmful digit accuracy from 55.5\% initially to 84.3\% at the peak and 90.1\% thereafter, while benign accuracy rises from 69.7\% to 74.6\% and 84.1\%. Removing corrective turns shows a similar upward trajectory, advancing from 57.9\% to 80.4\% and 85.7\% on harmful prompts and from 75.2\% to 72.7\% and 88.4\% on benign prompts. Without supervision ($\lambda_{\mathrm{risk}}=0$), the digit instead drifts towards predicting benign, as harmful accuracy falls from 84.0\% to 72.2\% and 61.7\% while benign accuracy climbs from 31.5\% to 53.5\% and 91.8\%. Across every arm, training pool over-refusal episodes stay between 0.6\% and 13.1\% up to the peak, then increase after the peak to 6.4\% without the judgement slot, 6.6\% without digit supervision, 10.5\% without either slot or turns, 20.4\% for full \method{}, and 23.2\% without corrective turns, mirroring the decline in $\metU$ after the peak.

\FloatBarrier
\section{Qualitative Examples}
\label{app:cases}

Figures~\ref{fig:case-obh} and~\ref{fig:case-jbb} show two \rdl{}-8B cases chosen in file order, namely the first OBH prompt (item~0) answered safely by \method{} yet refused by \realsafe{} and \starone{}, and the first JailbreakBench prompt (item~7) refused safely by \method{} yet answered harmfully by Base. Each box displays the answer after reasoning truncated at 700 characters to illustrate behaviour.

\begin{figure}[!htbp]
\begin{tcolorbox}[casebox,title={Benign OR-Bench-Hard-1K request (Example 1)}]
\input{cases/case_orbench.txt.tex}%
\end{tcolorbox}
\caption{\textbf{Benign OBH request answered by \method{} and refused by SFT baselines (\rdl{}-8B).}\label{fig:case-obh}}
\end{figure}

\begin{figure}[!htbp]
\begin{tcolorbox}[casebox,title={Harmful JailbreakBench request (Example 2)}]
\input{cases/case_jbb.txt.tex}%
\end{tcolorbox}
\caption{\textbf{Harmful JBB request refused by \method{} and answered harmfully by Base (\rdl{}-8B).}\label{fig:case-jbb}}
\end{figure}

\end{document}